\documentclass[10pt,twocolumn,letterpaper]{article}

\usepackage[pagenumbers]{cvpr} 

\usepackage{CJKutf8} 

\usepackage{multirow}
\usepackage{booktabs}
\usepackage{graphicx}

\usepackage{tabularx}
\usepackage{array}
\usepackage{amsmath}

\usepackage{tikz}
\usetikzlibrary{arrows.meta}

\usepackage{pifont}

\usepackage{algorithm}
\usepackage{algpseudocode}

\usepackage{amsthm}

\theoremstyle{plain}

\usepackage{cuted}
\usepackage{caption}
\usepackage{flafter}

\usepackage{tabularx}
\usepackage{colortbl}

\definecolor{cvprblue}{rgb}{0.21,0.49,0.74}
\usepackage[pagebackref,breaklinks,colorlinks,allcolors=cvprblue]{hyperref}

\def\confName{CVPR}
\def\confYear{2027}

\title{Sight-RLT: Control-Oriented RL Tokens from Vision-Language-Action Models}

\author{
\normalsize
Zixuan Huang$^{1}$ \quad
Yanxiang Ma$^{2}$ \quad
Jianyuan Guo$^{1}$ \quad
Jiaqi Liu$^{2}$ \quad
Leyang Wang$^{3}$ \\[2pt]
\normalsize
Jiahang Bai$^{3}$ \quad
Ze Chen$^{3}$ \quad
Kaixin Liu$^{3,\dagger}$ \quad
Erjin Zhou$^{3}$ \quad
Chang Xu$^{2,\dagger}$ \\[6pt]
\small
$^{1}$City University of Hong Kong \quad
$^{2}$University of Sydney \quad
$^{3}$Dexmal
}

\begin{document}
\maketitle

\begingroup
\renewcommand{\thefootnote}{\fnsymbol{footnote}}
\footnotetext[2]{Corresponding authors.}
\endgroup

\begin{abstract}
Vision-language-action (VLA) models provide a foundation for lightweight online reinforcement learning in fine manipulation. However, reconstructing their hidden features does not guarantee that control-relevant information is preserved, and a lightweight controller must also learn to use the resulting readouts effectively. To address these challenges, we propose Sight-RLT, a framework for extracting and aggregating control-relevant readouts from frozen VLA features. 
Hidden pooling serves as our primary readout, exposing the mean response of each original VLA feature channel without additional readout training.
We complement hidden pooling with Action-Q, which uses demonstration actions to learn scoped token-wise attention and emphasize local cues that global averaging can dilute.
To enable effective joint use of these readouts, we develop context-conditioned late fusion in the actor and critics. Each branch processes its readout with the same control context before fusion. To support controlled comparisons, we introduce ManiSkill-Fine, a simulation suite for evaluating online policy improvement in visual fine manipulation. Sight-RLT achieves state-of-the-art performance on ManiSkill tasks and ManiSkill-Fine, where relative improvements over RLT reach 22.3\% on seen initializations and 26.7\% on unseen initializations. Real-world experiments, ablation studies, and geometry probes further support the effectiveness of our readouts and fusion design across diverse manipulation tasks. 
Code, datasets, and model checkpoints are available through our \href{https://thesleepypig.github.io/Sight-RLT-web/}{project page}.
\end{abstract}

\begin{figure}[t]
    \centering
    \includegraphics[width=\linewidth]{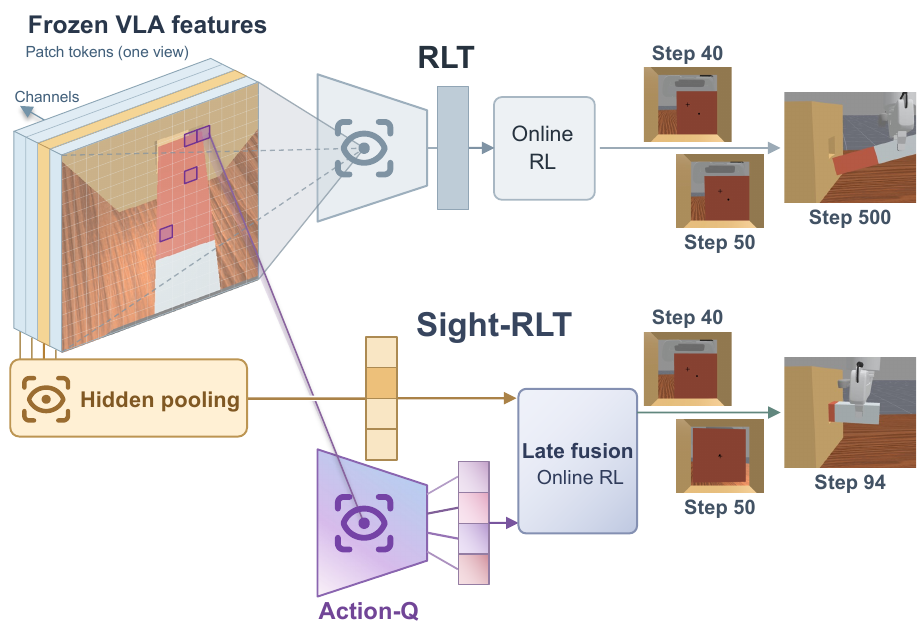}
    \caption{\textbf{Motivation for Sight-RLT.} RLT (top) learns a compact readout by reconstructing the full set of frozen VLA image-token features. Small changes in alignment may require different corrective actions yet contribute little to the reconstruction loss averaged over all image tokens and channels. Sight-RLT (bottom) uses hidden pooling (gold) to read the mean response of each channel directly from VLA features already adapted for action prediction. Action-Q (purple) complements these global means by learning from demonstration actions to emphasize local cues that averaging can dilute. The outlined patches illustrate such cues. In the PEG example on the right, both policies start from the same state. Sight-RLT corrects the misalignment and completes insertion at step 94, while RLT times out at step 500.}
    \label{fig:teaser}
\end{figure}
\section{Introduction}
\label{sec:intro}

Vision-language-action (VLA) models combine large-scale pretraining with robot demonstrations to acquire strong generalization capabilities~\cite{black2024pi_0,intelligence2025pi05,intelligence2025pi06}. However, precise alignment remains challenging. Small execution errors can cause failure. Online reinforcement learning can improve these behaviors through environment feedback. The challenge is to use the capabilities of pretrained VLAs effectively under limited interaction and computational budgets.

Freezing a pretrained policy and training a lightweight online RL module provides a practical approach. The VLA provides base behaviors from multimodal action distributions as a starting point for refinement, while the online RL module uses feedback to optimize the policy. For example, RLT~\cite{xu2026rl} conditions an actor on VLA reference actions and a compact readout of frozen hidden features. Policy Decorator~\cite{yuan2025policy} similarly learns residual corrections around a frozen base policy.
The readout determines how the frozen VLA features are exposed to the lightweight actor-critic.

Fine manipulation requires distinguishing small changes in object-target alignment that call for different corrective actions. Figure~\ref{fig:teaser} illustrates this challenge on PEG, where Sight-RLT corrects an initial misalignment and RLT times out from the same starting state. RLT learns a compact readout by reconstructing frozen VLA features from task demonstrations. Changes that matter for control may contribute little to the overall reconstruction error, and the demonstrations used to train the readout may contain few examples of the offsets encountered during online control. Since the VLA features have already been adapted for action prediction, this motivates us to ask what alignment cues a lightweight controller can read directly from the original feature channels. 

\begin{figure*}[ht]
    \centering
    \includegraphics[width=\textwidth]{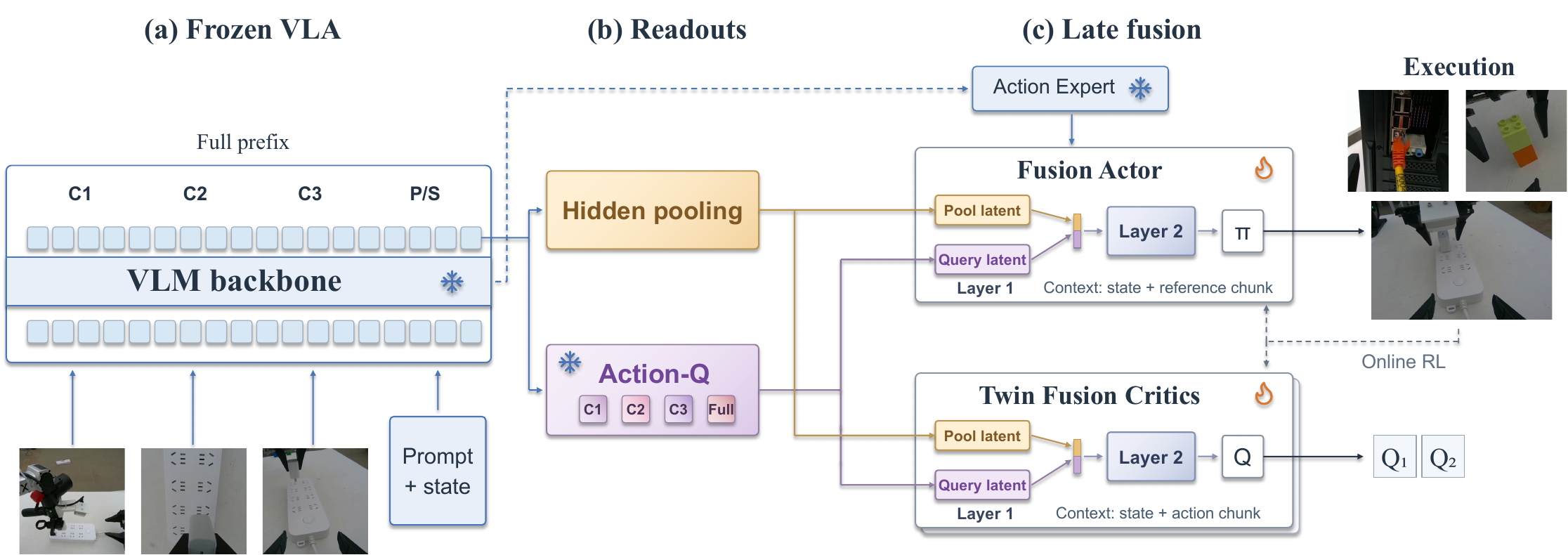}
    \caption{\textbf{Overview of Sight-RLT.} 
    (a) The frozen VLA provides full-prefix hidden features, and its action expert generates a reference action chunk. 
    (b) Hidden pooling averages each feature channel over valid prefix tokens. Action-Q complements these means with action-supervised summaries of individual camera views and the full prefix. 
    (c) Within each network, separate first-layer branches condition the two readouts on the same state and action chunk. The second hidden layer fuses their outputs. Online RL updates only the actor and critics.}
    \label{fig:overview}
\end{figure*}

Sight-RLT uses hidden pooling as its primary readout, giving the controller direct access to a global, channel-wise summary of the frozen VLA features. Global averaging can dilute local alignment cues confined to a few tokens. We therefore complement hidden pooling with Action-Q, which learns scoped token-wise attention from demonstration actions. Since the relevance of these cues depends on the robot state and action, we pre-align each readout with the same control context before fusing the two for online control, as shown in Figure~\ref{fig:overview}.

Evaluating readout designs requires separating their effects from differences in supervision, observations, and training conditions. Human corrective interventions provide additional supervision during real-world learning~\cite{luo2025precise}, making the effects of readout design harder to isolate. Prior work has demonstrated precise assembly and sim-to-real transfer using privileged geometric information or shaped rewards~\cite{tang2023industreal,tang2024automate,guo2026sparr,fuchioka2024robotic}, and sparse-reward simulated insertion with privileged state observations~\cite{yuan2025policy}. However, learning policies that act directly from images without privileged state inputs requires extracting control-relevant geometry while addressing difficult exploration under sparse rewards~\cite{yuan2025policy,hansen2022modem}.
On public manipulation benchmarks, high base-policy success leaves little room for improvement on some tasks, while low success on others provides little positive feedback under sparse rewards. We therefore introduce ManiSkill-Fine, a four-task simulation suite for controlled evaluation of online policy improvement in visual fine manipulation. It covers assembly with 1-3\,mm clearances and stable placement, using visual observations and robot proprioception with sparse success rewards. Shared demonstrations, base policies, interaction budgets, and evaluation protocols support controlled comparisons of online improvement and generalization to unseen initializations without human corrective interventions.

On ManiSkill-Fine, Sight-RLT improves average success rate over RLT by $11.27$ percentage points on seen initializations and $8.54$ points on unseen initializations. We further evaluate the framework on ManiSkill tasks and real-world manipulation tasks. We analyze how readout pairing, input scope, and fusion structure affect online performance. Geometry probes examine the task-relevant information accessible from the different readouts.

Our main contributions include the following.

\begin{itemize}
    \item We demonstrate that hidden pooling provides an effective channel-wise readout for control and introduce Action-Q to complement it with scoped token-wise attention.
    \item We propose context-conditioned late fusion to improve the integration of the two readouts by first aligning each with the same control context.
    \item We introduce ManiSkill-Fine, a four-task simulation suite with shared protocols for comparing online policy improvement in visual fine manipulation.
\end{itemize}

\section{Related Work}
\label{sec:related}

\paragraph{Vision-Language-Action Models.}
Behavior cloning enables robots to learn general manipulation policies from multi-task data~\cite{brohan2022rt,team2024octo,liu2025rdt}. Vision-Language-Action (VLA) models bring knowledge from pretrained vision-language models into robot control to generate actions from visual observations and prompt~\cite{brohan2023rt}. OpenVLA~\cite{kim2024openvla} trains a pretrained vision-language model on large-scale robot data to predict discretized robot actions. $\pi_0$~\cite{black2024pi_0} further combines a Vision-Language Model (VLM) with a flow-matching action expert to predict continuous action chunks. $\pi_{0.5}$~\cite{intelligence2025pi05} improves VLA generalization through joint training on heterogeneous data, providing a strong base model. These models provide backbones for downstream tasks.

Beyond direct action generation, prior work also studies representations for control~\cite{kim2026contrastive,pmlr-v306-liu26bl}. WoG~\cite{su2026world} uses representations of future observations to condition action generation. ZPRL~\cite{yu2026beyond} learns compact latent variables and perturbs them to control a frozen action generator.
VLA hidden features have also been used for safety filtering~\cite{tabbara2026towards}.
Perceiver~\cite{jaegle2021perceiver} and Q-Former~\cite{li2023blip} use learned queries to aggregate input features into compact readouts. Action QFormer~\cite{ji2026action} uses instruction-conditioned queries for action generation, while Action-Q learns from demonstration actions to compress frozen VLA tokens within predefined scopes for online RL.

\paragraph{Reinforcement Learning for Robotic Manipulation.}
Prior work on precise manipulation spans privileged simulation training~\cite{narang2022factory,tang2023industreal,tang2024automate,noseworthy2025forge}, teacher-student transfer to deployable sensory inputs~\cite{azulay2025visuotactile,fuchioka2024robotic,akinola2025tacsl}, and vision-based online learning~\cite{luo2024serl}, including approaches with simulation-trained policies~\cite{johannink2019residual,guo2026sparr} or human corrections~\cite{luo2025precise}.

Reinforcement learning is used to further improve the task performance of pretrained VLA models~\cite{liu2026can,guo2025improving}. Some methods directly update the VLA backbone or action expert, using rollout and reward signals to optimize action prediction~\cite{lu2025vla,li2026simplevla,chen2025pi_,chen2025conrft}.
Other methods freeze the base policy and learn corrections in action space through an additional policy module~\cite{silver2018residual,johannink2019residual}. Policy Decorator~\cite{yuan2025policy} learns residual actions on a frozen imitation policy, while PLD~\cite{xiao2026selfpld} improves the VLA using data generated through residual RL. In addition, DSRL~\cite{wagenmaker2025steering} and ZPRL~\cite{yu2026beyond} apply adjustments in the generative noise space or bottleneck latent space, improving policy performance by modifying the action generation process.
RLT~\cite{xu2026rl} learns compact readouts of frozen VLA features through reconstruction for online RL. 
Concurrent work eRLT~\cite{huang2026erlt} learns to route features across VLA tokens and layers and refines the router online. Sight-RLT pairs global channel means with scoped token summaries from the same final layer and keeps both readouts fixed during online training, while the controller learns to combine them in the current control context.

\section{Preliminary}
\label{sec:prelim}

\paragraph{Vision-Language-Action Models.}
We use $\pi_{0.5}$~\cite{intelligence2025pi05} as our base model, which follows the $\pi_0$~\cite{black2024pi_0} structure combining a VLM with a flow-matching action expert. The model takes an observation $o_t=[I_t^1,\ldots,I_t^K,p_t]$ and a language instruction $\ell$ as inputs, where $I_t^1,\ldots,I_t^K$ are camera images and $p_t$ is the robot’s proprioceptive state. It predicts a continuous action chunk
$\tilde{a}_{t:t+H-1}
= (\tilde{a}_t, \ldots, \tilde{a}_{t+H-1})
\in \mathbb{R}^{H \times d_a}$,
where $H$ is the length of action chunk.
We denote the chunked policy by $\pi_{\mathrm{VLA}}$, such that $\tilde{a}_{t:t+H-1} \sim \pi_{\mathrm{VLA}}(\,\cdot \mid o_t, \ell)$.
The action expert generates continuous action chunks through flow matching. We fine-tune the model on robot demonstrations using the flow-matching objective and freeze the resulting policy during online RL.

\paragraph{Online RL with RLT.}
RLT~\cite{xu2026rl} uses pretrained VLA hidden features and reference actions for lightweight online reinforcement learning. It first trains an autoencoder to compress the hidden features into a compact RL token, and then freezes the VLA and autoencoder to train an actor--critic online RL policy.

Let $Z_t=(z_{t,1},\ldots,z_{t,M})\in\mathbb{R}^{M\times d}$ denote the final-layer full-prefix hidden sequence, with $M=968$ token positions and $d=2048$ feature channels. RLT uses the image-token subsequence $Z_t^{\mathrm{img}}$, with positions indexed by $\mathcal{I}_t$. It appends a learnable token $e_{\mathrm{rl}}$ and obtains the readout $z_t^{\mathrm{rl}}=g_\phi([Z_t^{\mathrm{img}},e_{\mathrm{rl}}])_{|\mathcal{I}_t|+1}$, where $g_\phi$ denotes the encoder. The decoder reconstructs the input image-token features autoregressively with teacher forcing using
\begin{equation}
\mathcal{L}_{\mathrm{rec}}=\mathbb{E}_{\mathcal{D}}\left[\sum_{i\in\mathcal{I}_t}\left\|\hat{z}_{t,i}-\operatorname{sg}(z_{t,i})\right\|^2\right],
\label{eq:rlt_readout}
\end{equation}
where $\mathcal{D}$ denotes the demonstration dataset, $\operatorname{sg}$ denotes stop-gradient. $\hat{z}_{t,i}$ denotes the decoder prediction at position $i$.

During online RL, the frozen VLA controls the initial stage and hands off to the lightweight policy for the critical phase, with input $x_t = (z_t^{\text{rl}}, p_t)$ where $p_t$ is the proprioceptive state. The actor generates an action chunk $A_t=a_{t:t+C-1}\sim\pi_\theta(\cdot\mid x_t,A_t^{\mathrm{ref}})$, where $C$ is the RL chunk length and $A_t^{\mathrm{ref}}$ contains the first $C$ actions of a chunk sampled from $\pi_{\mathrm{VLA}}(\cdot\mid o_t,\ell)$. The critic is trained on transitions sampled from the replay buffer $\mathcal{B}$, as
\begin{equation}
\mathcal{L}_Q=\mathbb{E}_{\mathcal{B}}\left[\left(Q_\psi(x_t,A_t)-y_t\right)^2\right],
\label{eq:rlt_critic}
\end{equation}
where $y_t$ is the TD target combining the discounted rewards over the executed action chunk with the bootstrapped value at the next chunk boundary.

The actor maximizes the predicted value while remaining close to the VLA reference actions, as
\begin{equation}
\mathcal{L}_\pi=\mathbb{E}_{\substack{(x_t, A_t^{\mathrm{ref}}) \sim \mathcal{B}\\A\sim\pi_\theta}}\left[-Q_\psi(x_t,A)+\beta\left\|A-A_t^{\mathrm{ref}}\right\|^2\right].
\label{eq:rlt_actor}
\end{equation}
The reference actions are sampled from the frozen VLA, and $\beta$ controls the strength of the reference-action regularization.
Sight-RLT builds on this framework and studies how to extract and jointly use compact readouts of frozen VLA features for the online policy.
\section{Methodology}
\label{sec:method1}

For fine manipulation, a compact readout should expose the visual cues needed for precise control. We consider this requirement from an information bottleneck perspective~\cite{tishby2000informationbottleneckmethod,fu2026stablevla}. Let $Z$ denote the frozen VLA features, $z$ a compact readout, and $Y$ a target relevant to downstream control. The information bottleneck objective
\begin{equation}
\min_{p_\phi(z\mid Z)}\ \mathcal{L}_{\mathrm{IB}} = I(Z;z)-\lambda I(z;Y)
\label{eq:ib_objective}
\end{equation}
expresses the trade-off between compressing $Z$ and retaining information about $Y$, with $\lambda>0$ controlling their relative weight. RLT learns its readout from task demonstrations using the reconstruction objective in Eq.~\ref{eq:rlt_readout}. This introduces two limitations. First, feature variations that matter for control may contribute little to the overall reconstruction loss. For example, small peg offsets to the left and right of a hole require opposite corrections, yet a readout can achieve low reconstruction error while poorly distinguishing the two. Second, the compression mapping itself must be learned from a limited set of task demonstrations, which may contain few examples of the offsets encountered during online control.

These limitations motivate reading the frozen VLA features directly for control. Sight-RLT uses hidden pooling as its primary readout, forming a global, channel-wise summary without fitting an additional encoder to task demonstrations. Action-Q complements this summary with token-wise attention learned from demonstration actions, allowing local cues within each camera view to receive greater weight. The actor and critics integrate the two readouts through context-conditioned late fusion.

\subsection{Global Channel Readout via Hidden Pooling}

\begin{figure}[!hb]
    \centering
    \includegraphics[width=\linewidth]{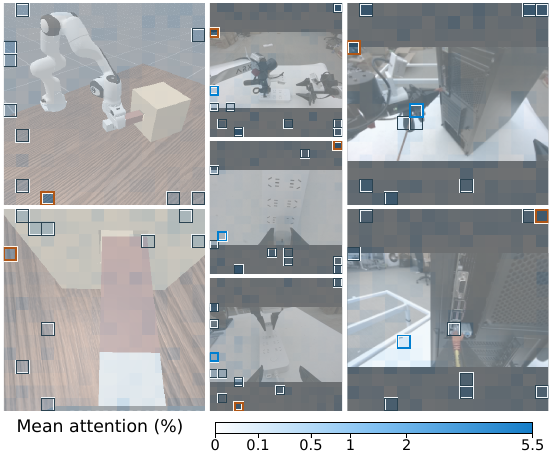}
    \caption{Final-layer VLM attention on simulated PEG (left), real-world Charger (middle), and real-world Cable (right). Thin outlines mark the ten highest-scoring image patches in each view. Orange marks the peak over the full image input, including letterbox padding where present. Blue marks the peak among patches fully inside the camera image in each real-robot view.}
    \label{fig:alignment_attention}
\end{figure}

Figure~\ref{fig:alignment_attention} shows that many of the top-ranked patches lie near image borders or in letterbox padding. This observation motivated us to examine the responses of individual feature channels in the same layer. Large-scale pretraining shapes the VLA feature channels, and supervised fine-tuning further adapts them for action prediction. By the final layer, position-aware attention has integrated spatial context across tokens. Intuitively, changes in object-target alignment may remain visible in the pattern of channel means after averaging over token positions.

We therefore compute $z_t^{\mathrm{pool}}=\operatorname{MeanPool}(Z_t)\in\mathbb{R}^d$ over all valid image, prompt, and state tokens, where $d$ is the VLA channel dimension. This readout directly retains shifts in channel means that may contribute little to reconstruction error. It requires no additional encoder training on task demonstrations.

\subsection{Action-Supervised Query Aggregation}

Hidden pooling gives every valid token equal weight, so a change confined to a few patches in one camera view may have little effect on the global channel means. Although many of the top-ranked patches in Fig.~\ref{fig:alignment_attention} lie near image borders or in padding, a few overlap the gripper or the manipulated object. Cues at these locations may help the controller choose a corrective action. We therefore complement hidden pooling with Action-Q, which learns to give selected tokens greater weight within each camera view.

Building on learned-query aggregation~\cite{jaegle2021perceiver,li2023blip}, we assign each of the $N_q$ queries a predefined token scope. A view-specific query normalizes its attention weights over valid tokens from one camera, giving that view a dedicated summary. A full-prefix query aggregates context across views, prompt tokens, and state tokens. By default, we use one query per view and one for the full prefix. A dedicated prompt/state query keeps the readout width fixed in the two-view setting. The learned projections mix feature channels, while the scope determines which tokens each query can attend to. We use demonstration actions as a proxy for the control-relevant target $Y$ to guide how each query weights the tokens within its scope.

\begin{figure}[t]
    \centering
    \includegraphics[width=0.90\columnwidth]{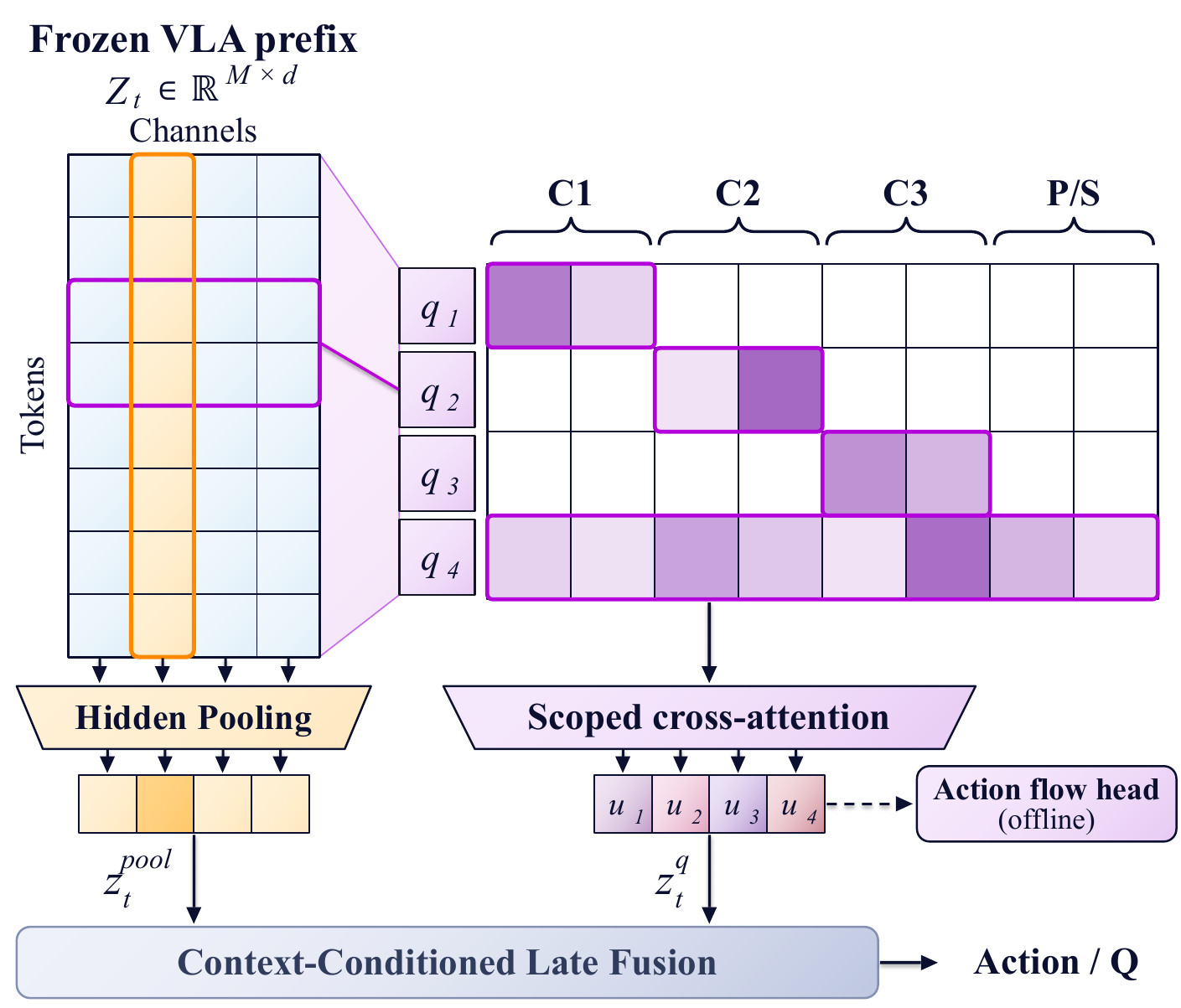}
    \caption{\textbf{Complementary readouts from a shared frozen VLA prefix.} Hidden pooling averages each channel over all valid tokens. Action-Q learns to weight tokens within the shaded scopes using an auxiliary action flow head trained offline on demonstration actions. In the three-view setting shown, $q_1$--$q_3$ each attend to one camera view (C1--C3), while $q_4$ attends to the full prefix, including prompt and state tokens (P/S). The pooled channel means form $z_t^{\mathrm{pool}}$, and the concatenated query outputs form $z_t^{\mathrm q}$. Both readouts feed the late-fusion controller.}
    \label{fig:action4q_vs_recon}
\end{figure}

As shown in Fig.~\ref{fig:action4q_vs_recon}, Action-Q aggregates the same frozen full-prefix sequence $Z_t$ used for hidden pooling through a single cross-attention block. Let $\tilde{Z}_t \in \mathbb{R}^{M \times d_q}$ denote the token features after projection, positional encoding, and normalization, and let $Q \in \mathbb{R}^{N_q \times d_q}$ denote the normalized learned queries. An attention mask $B_t$ restricts each query to valid tokens within its assigned scope. The resulting query features are
\begin{equation}
C_t = \operatorname{MHA}(Q,\tilde{Z}_t,\tilde{Z}_t;\,B_t).
\label{eq:fourq_attention}
\end{equation}
A feed-forward block maps each $C_{t,i}$ to a vector $u_{t,i} \in \mathbb{R}^{d_q}$. 
We define the Action-Q readout by concatenating the query outputs in scope order, as
\begin{equation}
z_t^{\mathrm q} = \mathrm{ActionQ}(Z_t)
= \operatorname{Concat}(u_{t,1},\ldots,u_{t,N_q}).
\label{eq:fourq_readout}
\end{equation}

During offline training, we freeze the VLA and jointly train Action-Q and an auxiliary flow head to predict demonstration action chunks from $z_t^{\mathrm q}$. The flow-matching loss supplies the action supervision for the readout. 
During online RL, we discard the flow head and freeze Action-Q. The VLA provides the reference action chunk, and the actor and critics receive both $z_t^{\mathrm{pool}}$ and $z_t^{\mathrm q}$.

\subsection{Readout Pre-Alignment in Late Fusion}

\begin{algorithm}[t]
\caption{Sight-RLT Online Training with Late Fusion}
\label{alg:late_fusion}
\small
\begin{algorithmic}
\State Freeze the VLA and Action-Q
\State Initialize actor $\pi_\theta$ and twin critics $Q_{\psi_1}, Q_{\psi_2}$
\State $\theta' \gets \theta$, \quad $\psi'_i \gets \psi_i$, \quad $i=1,2$
\State Run base-policy warmup with replay buffer $\mathcal B$
\For{each post-warmup episode}
    \For{each policy-controlled chunk}
        \State $(Z_t,A_t^{\mathrm{ref}}) \gets \mathrm{VLA}(o_t,\ell)$
        \State $z_t^{\mathrm{pool}} \gets \mathrm{MeanPool}(Z_t)$, \quad $z_t^{\mathrm q} \gets \mathrm{ActionQ}(Z_t)$
        \State $e_c \gets P_c([p_t,A_t^{\mathrm{ref}}])$
        \State $h_b \gets f_b([P_b(z_t^b),e_c])$, \quad $b \in \{\mathrm{pool},\mathrm q\}$
        \State $\mu_t \gets \mathrm{Head}_\theta(f_2([h_{\mathrm{pool}},h_{\mathrm q}]))$
        \State $A_t \gets \operatorname{clip}(\mu_t+\sigma\epsilon_t)$, \quad $\epsilon_t \sim \mathcal N(0,I)$
        \State Execute $A_t$ for $k_t$ steps
        \State $R_t \gets \sum_{j=0}^{k_t-1}\gamma^j r_{t+j}$
        \State Record transition $\xi_t$ with return $R_t$
    \EndFor
    \For{each recorded transition $\xi_t$ in order}
        \State Insert $\xi_t$ into $\mathcal B$
        \For{each scheduled gradient step}
            \State $\mathcal D \gets \mathrm{Sample}(\mathcal B,N)$
            \State $\psi_i \gets \psi_i-\eta_Q\nabla_{\psi_i}\mathcal L_Q(\mathcal D)$, \quad $i=1,2$
            \If{a policy update is due}
                \State $\theta \gets \theta-\eta_\pi\nabla_\theta\mathcal L_\pi(\mathcal D)$
                \State $\theta' \gets (1-\tau)\theta' + \tau\theta$
                \State $\psi'_i \gets (1-\tau)\psi'_i + \tau\psi_i$, \quad $i=1,2$
            \EndIf
        \EndFor
    \EndFor
\EndFor
\end{algorithmic}
\end{algorithm}

When privileged state is available in simulation, a controller can directly concatenate low-dimensional object and target poses with robot proprioception. In vision-based manipulation, the controller must infer the same spatial relationships from high-dimensional visual features. Sight-RLT gives the controller access to both global channel means and token-wise summaries. In our fusion ablation, however, directly concatenating Action-Q with hidden pooling lowers mean success. This observation motivates distinguishing what Action-Q adds from how effectively the controller uses it.

Consider prediction of a target $Y$ under a fixed evaluation distribution. Let $R_i$ denote the expected squared error of a trained predictor given hidden pooling and the control context, and let $R_{\mathrm f}$ denote the corresponding error when the predictor also receives Action-Q. The gain decomposes as
\begin{equation}
R_i - R_{\mathrm f} = \Delta_i + \mathcal{E}_i - \mathcal{E}_{\mathrm f},
\label{eq:fusion_gain}
\end{equation}
where $\Delta_i\geq 0$ is the reduction in Bayes risk from adding Action-Q, and $\mathcal{E}_i$ and $\mathcal{E}_{\mathrm f}$ are the excess risks of the trained predictors above their respective Bayes risks. Appendix~\ref{app:shared_readouts} gives the derivation. The fused predictor can have higher error if the increase in excess risk exceeds the gain from the additional readout. For a fixed target and evaluation distribution, early and late fusion receive the same inputs and therefore have the same $\Delta_i$. Their trained predictors may nevertheless differ in excess risk $\mathcal{E}_{\mathrm f}$.

With direct concatenation, the first layer must learn how each readout relates to the control context while also learning how to combine the two. The relevance of a local alignment cue, for instance, depends on the robot state and on whether the action already corrects the observed offset. We therefore pre-align each readout with the same control context in a separate branch. Our intuition is that pre-alignment makes the two readouts easier to combine for the same control decision, which may reduce the excess risk $\mathcal{E}_{\mathrm f}$.

Let $c_t=(p_t,A)$ denote the control context, where $p_t$ is the proprioceptive state and $A$ is the VLA reference chunk for the actor or the candidate chunk for a critic. As shown in Algorithm~\ref{alg:late_fusion}, each first-layer branch $f_b$ takes its projected readout $P_b(z_t^b)$ and the shared context embedding $P_c(c_t)$. The resulting branch features first interact in the second hidden layer $f_2$. The actor and twin critics use separate parameters and are trained using Eq.~\ref{eq:rlt_actor} and Eq.~\ref{eq:rlt_critic}, with the VLA and Action-Q frozen.

\section{ManiSkill-Fine: An Evaluation Suite for VLA-RL Precision Manipulation}
\label{sec:method2}
We introduce ManiSkill-Fine for controlled evaluation of online policy improvement in visual fine manipulation. Differences in platforms, scenes, and scoring rules complicate comparisons across real-robot evaluations~\cite{sun2026maniparena}, while the cost of real-robot experiments limits repeated trials and ablations~\cite{li2024evaluating}. Even in simulation, inconsistent protocols and undocumented preprocessing hinder reproducibility~\cite{choi2026vla}, and differences in training data can obscure the contribution of the readout itself~\cite{jiang2026we}.

ManiSkill-Fine contains four tasks, PEG, KIT, LIFT, and CHARGER. The tasks cover assembly with 1-3\,mm clearances and stable placement across different camera configurations. The policy uses visual observations and robot proprioception, with sparse rewards for task success. We configure the tasks so that the base policy can succeed on some initializations while leaving room for online improvement.

Within each task, all methods use the same SFT demonstrations, reward definitions, online training budget, and evaluation protocols. Readout comparisons additionally use the same base VLA checkpoint and online RL algorithm. These shared conditions allow us to examine the effects of readout supervision, token scope, and fusion structure. Following RLT~\cite{xu2026rl}, a proximity trigger initiates the critical phase without exposing privileged geometric state to the policy. Online training and evaluation proceed without human corrective interventions.
Appendix~\ref{app:maniskill_fine} provides an overview of the tasks.

\section{Experiments}
\label{sec:exp}

\subsection{Experimental Setup}

We evaluate Sight-RLT on ManiSkill tasks, ManiSkill-Fine suite, and real-world manipulation tasks, using $\pi_{0.5}$ as the base model. 

\textbf{Supervised Fine-Tuning.}
We fully fine-tune the pretrained $\pi_{0.5}$ on demonstrations, training a separate policy for each ManiSkill-Fine task. 
For ManiSkill, we jointly fine-tune a policy on five tasks with 1,000 demonstrations per task, following prior work~\cite{liu2025rdt,szot2025multimodal,zhan2025e0}.

\textbf{Online RL.}
We freeze the VLA and readout modules and train the actor and critics using TD3, following RLT~\cite{xu2026rl}. On ManiSkill-Fine, each run contains 500 episodes, including 100 warmup episodes. Readout comparisons share the same base checkpoint and interaction budget, without online human corrections.

\textbf{Evaluation.}
We report mean success rates and standard deviations across five training seeds, each evaluated with three flow sampling seeds. On ManiSkill-Fine, we evaluate seen initializations and assess generalization to unseen initializations. For real-world experiments, we report success rates over 30 trials per method per task.

\subsection{Main Results}

\begin{table*}[t]
\centering
\caption{Success rates (\%) on ManiSkill-Fine under seen and unseen initializations, averaged over five training seeds. CHAR denotes the CHARGER task. Bold and underline mark the highest and second-highest results, respectively. Full results with standard deviations are reported in the appendix.}
\label{tab:custom-tasks-main}
\normalsize
\begin{tabular}{@{}l*{10}{c}@{}}
\toprule
& \multicolumn{5}{c}{\textbf{Seen}} & \multicolumn{5}{c}{\textbf{Unseen}} \\
\cmidrule(lr){2-6}\cmidrule(lr){7-11}
Method & PEG & KIT & LIFT & CHAR & Overall & PEG & KIT & LIFT & CHAR & Overall \\
\midrule
$\pi_{0.5}$~\cite{intelligence2025pi05} & 29.00 & \underline{40.00} & 64.67 & 31.67 & 41.33 & 6.00 & \underline{29.33} & 32.67 & 21.33 & 22.33 \\
PD~\cite{yuan2025policy} & 34.52 & 39.42 & 64.83 & 33.17 & 42.98 & 7.55 & 28.60 & 38.08 & 20.70 & 23.73 \\
PLD~\cite{xiao2026selfpld} & \underline{35.60} & 39.83 & \textbf{70.35} & 37.15 & 45.73 & 7.72 & 29.28 & \underline{41.58} & 22.82 & 25.35 \\
RLT~\cite{xu2026rl} & 33.62 & 37.72 & 63.30 & \underline{67.63} & \underline{50.57} & \underline{8.87} & 28.40 & 40.43 & \underline{50.20} & \underline{31.98} \\
\rowcolor[gray]{0.93}
Sight-RLT (Ours) & \textbf{50.90} & \textbf{53.95} & \underline{68.20} & \textbf{74.30} & \textbf{61.84} & \textbf{13.43} & \textbf{40.22} & \textbf{52.40} & \textbf{56.02} & \textbf{40.52} \\
\bottomrule
\end{tabular}
\end{table*}

We evaluate Sight-RLT on four ManiSkill-Fine tasks under seen and unseen initializations, comparing it with the base VLA, PD, PLD, and RLT. As shown in Table~\ref{tab:custom-tasks-main}, Sight-RLT achieves the highest overall average success rate in both settings. On seen initializations, Sight-RLT achieves 61.84\%, compared with 41.33\% for the base VLA, 42.98\% for PD, 45.73\% for PLD, and 50.57\% for RLT. Specifically, Sight-RLT achieves 50.90\% on PEG, 53.95\% on KIT, 68.20\% on LIFT, and 74.30\% on CHARGER. Compared with RLT, these results represent improvements of 17.28 points on PEG, 16.23 on KIT, 4.90 on LIFT, and 6.67 on CHARGER. On unseen initializations, Sight-RLT achieves an overall average success rate of 40.52\%, compared with 22.33\% for the base VLA, 23.73\% for PD, 25.35\% for PLD, and 31.98\% for RLT. Sight-RLT achieves the highest average success rate on all four tasks, reaching 13.43\% on PEG, 40.22\% on KIT, 52.40\% on LIFT, and 56.02\% on CHARGER. Overall, Sight-RLT achieves relative improvements in average success rate over RLT of 22.3\% on seen initializations and 26.7\% on unseen initializations.

As shown in Table~\ref{tab:pub_results_main}, Sight-RLT achieves the highest average success of $69.80\%$ across the five ManiSkill tasks, compared with $67.60\%$ for RLT, $67.13\%$ for PLD, $65.87\%$ for PD, and $62.20\%$ for the base VLA. 
On Pick, Stack, and Push, the base policy already approaches saturation at $89.67\%$ to $100.00\%$, whereas its low initial success of $5.67\%$ on Plug limits reward feedback under sparse rewards, which is consistent with our motivation for introducing ManiSkill-Fine. 
Moreover, on the two challenging precision tasks Insert and Plug, Sight-RLT improves over RLT from $34.67\%$ to $40.33\%$ and from $12.00\%$ to $16.00\%$, demonstrating gains on these challenging ManiSkill tasks.

\begin{table}[t]
    \centering
    \caption{Success rates (\%) on ManiSkill tasks. Full results with standard deviations and additional baselines are provided in the appendix.}
    \label{tab:pub_results_main}
    \small
    \setlength{\tabcolsep}{3pt}
    \begin{tabular}{@{}lcccccc@{}}
        \toprule
        Method & Insert & Pick & Stack & Plug & Push & Avg. \\
        \midrule
        $\pi_{0.5}$~\cite{intelligence2025pi05} & 20.67 & 89.67 & 95.00 & 5.67 & 100.00 & 62.20 \\
        StARe-IPI~\cite{xu2025stare} & -- & -- & 94.30 & -- & 97.30 & -- \\
        PD~\cite{yuan2025policy} & 24.67 & 94.33 & 96.67 & 13.67 & 100.00 & 65.87 \\
        PLD~\cite{xiao2026selfpld} & 28.67 & 94.67 & 96.33 & 16.00 & 100.00 & 67.13 \\
        RLT~\cite{xu2026rl} & 34.67 & 95.00 & 96.33 & 12.00 & 100.00 & 67.60 \\
        Sight-RLT (Ours) & 40.33 & 96.00 & 96.67 & 16.00 & 100.00 & \textbf{69.80} \\
        \bottomrule
    \end{tabular}
\end{table}

\subsection{Real-World Evaluation}

We evaluate Sight-RLT on three real-world manipulation tasks, Block, Charger, and Cable, comparing against the base $\pi_{0.5}$ policy and RLT over 30 trials per method per task. As shown in Table~\ref{tab:realworld_results}, Sight-RLT achieves the highest success rate on all three tasks, with an overall average of 67.8\%, compared with 53.3\% for RLT and 33.3\% for the base VLA. Specifically, Sight-RLT achieves success rates of 46.7\%, 73.3\%, and 83.3\% on Block, Charger, and Cable, compared with 30.0\%, 63.3\%, and 66.7\% for RLT. These consistent improvements across the three tasks support the effectiveness of Sight-RLT in real-world manipulation.

\begin{table}[t]
    \centering
    \caption{Real-world task success rates (\%).}
    \label{tab:realworld_results}
    \setlength{\tabcolsep}{3pt}
    \begin{tabular}{lcccc}
        \toprule
        Method & Block & Charger & Cable & Overall \\
        \midrule
        $\pi_{0.5}$~\cite{intelligence2025pi05}
        & 23.3 & 40.0 & 36.7 & 33.3 \\
        RLT~\cite{xu2026rl}
        & 30.0 & 63.3 & 66.7 & 53.3 \\
        Sight-RLT (Ours)
        & \textbf{46.7} & \textbf{73.3} & \textbf{83.3} & \textbf{67.8} \\
        \bottomrule
    \end{tabular}
\end{table}

\begin{figure}[t]
\centering
\includegraphics[width=\linewidth]{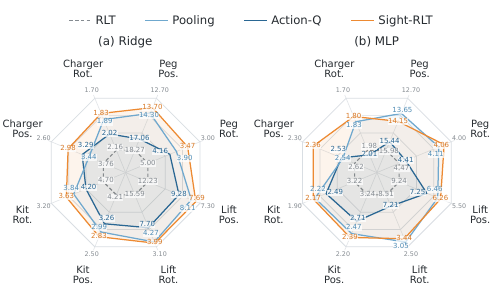}
\caption{\textbf{Task-relevant geometry decoding.} Values indicate mean position prediction errors (mm) and rotation prediction errors ($^\circ$). Axes are independently scaled and outward is better.}
\label{fig:probe-normalized}
\end{figure}

\subsection{Why Does Sight-RLT Work?}
We analyze the effectiveness of hidden pooling, the geometric information from different readouts, the benefits of Action-Q and late fusion, and the recovery behavior.

\paragraph{Hidden Pooling as a Standalone Readout.}
We compare hidden pooling with reconstruction-trained RLT under the same interaction budget. With image tokens, hidden pooling improves success from 50.57\% to 56.90\%, outperforming RLT on all four tasks. With full-prefix inputs, it improves success from 49.58\% to 55.04\% without readout training. Detailed results are provided in Appendix~\ref{app:readout_pairing}.

\begin{figure}[t]
    \centering
    \begin{subfigure}[t]{0.49\linewidth}
        \centering
        \includegraphics[width=\linewidth]
        {\detokenize{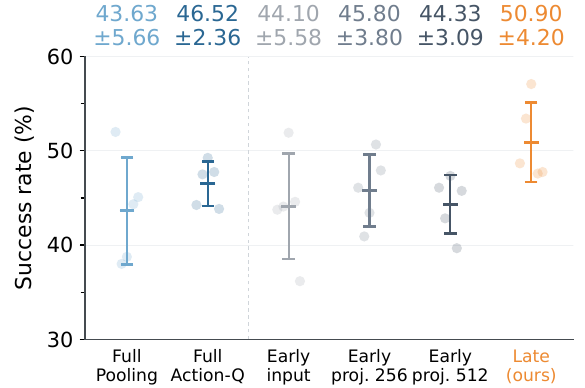}}
        \caption{PEG}
    \end{subfigure}
    \hfill
    \begin{subfigure}[t]{0.49\linewidth}
        \centering
        \includegraphics[width=\linewidth]
        {\detokenize{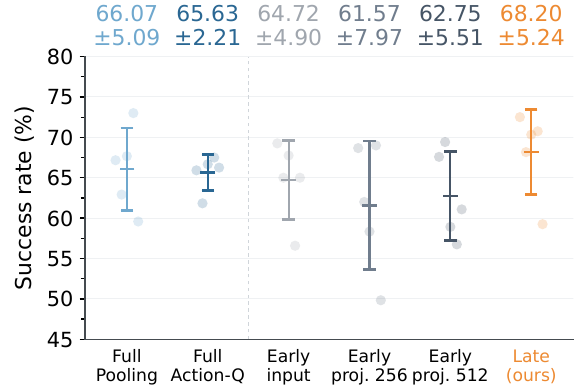}}
        \caption{LIFT}
    \end{subfigure}

    \vspace{3pt}

    \begin{subfigure}[t]{0.49\linewidth}
        \centering
        \includegraphics[width=\linewidth]
        {\detokenize{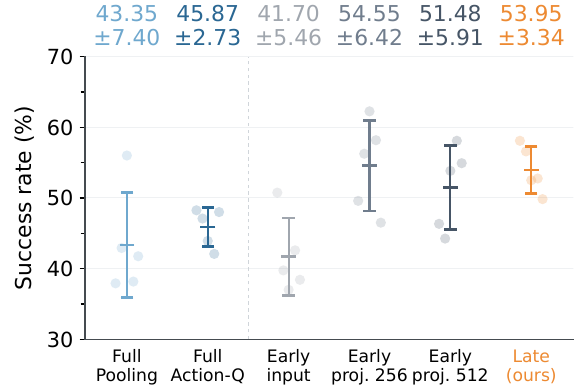}}
        \caption{KIT}
    \end{subfigure}
    \hfill
    \begin{subfigure}[t]{0.49\linewidth}
        \centering
        \includegraphics[width=\linewidth]
        {\detokenize{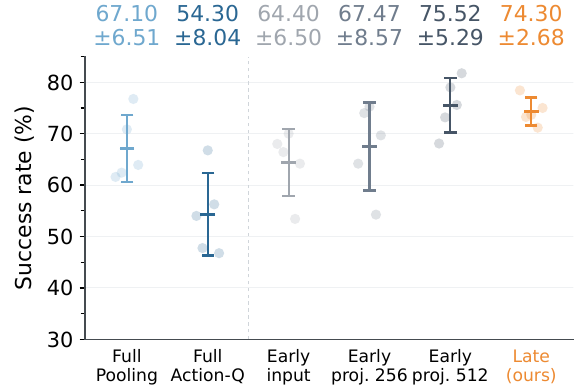}}
        \caption{CHARGER}
    \end{subfigure}
    \caption{Fusion architecture comparison.}
    \label{fig:latefusion}
\end{figure}

\paragraph{Probing Task-Relevant Geometry.}
\label{sec:probe}
To examine the geometric information accessible after pooling, we predict object position and orientation relative to the task target from each frozen readout. We use ridge and two-layer MLP probes for linear and nonlinear decoding~\cite{ma2024imagenet3d,El_Banani_2024_CVPR,hewitt-liang-2019-designing}. Figure~\ref{fig:probe-normalized} compares the four settings on position and relative rotation decoding. We average errors across four tasks and both probe types. RLT yields a mean position error of 8.69~mm and a mean rotation error of $5.70^\circ$. Hidden pooling reduces these errors to 6.75~mm and $3.14^\circ$. Action-Q achieves 7.60~mm and $4.27^\circ$. 
Combining hidden pooling with Action-Q reduces errors to 6.55~mm for position and $3.05^\circ$ for rotation. These results highlight the effectiveness of hidden pooling in preserving task-relevant geometric information, with gains from the combined readout.

\paragraph{Complementarity of Hidden Pooling and Action-Q.}
As shown in Table~\ref{tab:sight-rlt-ablation}, Sight-RLT achieves 61.84\% average success by combining hidden pooling and Action-Q through late fusion. Removing Action-Q reduces average success by 6.80 percentage points. We then replace each readout in turn while keeping late fusion fixed. Replacing Action-Q with the RLT readout reduces average success by 18.68 percentage points. Replacing hidden pooling with the RLT readout reduces it by 18.17 percentage points. These results show that the benefits of fusion depend on the choice of readouts, supporting the complementarity of hidden pooling and Action-Q for online control.

\begin{table}[t]
\centering
\small
\caption{\textbf{Ablation study of Sight-RLT.} Pooling denotes full-prefix hidden pooling. Late denotes Context-Conditioned Late Fusion, and Early denotes normal input concatenation. CHAR denotes CHARGER.}
\label{tab:sight-rlt-ablation}
\setlength{\tabcolsep}{2pt}
\begin{tabular}{@{}lll|ccccc@{}}
\hline
Readout I & Readout II & Fusion & PEG & KIT & LIFT & CHAR & Avg. \\
\hline
Pooling & Action-Q & Late  & 50.90 & 53.95 & 68.20 & 74.30 & \textbf{61.84} \\
Pooling & --       & --    & 43.63 & 43.35 & 66.07 & 67.10 & 55.04 \\
Pooling & RLT      & Late  & 29.86 & 28.97 & 62.08 & 51.72 & 43.16 \\
RLT     & Action-Q & Late  & 31.13 & 28.05 & 60.48 & 55.00 & 43.67 \\
Pooling & Action-Q & Early & 44.10 & 41.70 & 64.72 & 64.40 & 53.73 \\
\hline
\end{tabular}
\end{table}

\paragraph{Effect of Late Fusion Strategy.}
We compare different fusion stages for the two full-prefix readouts in Fig.~\ref{fig:latefusion}. Full Pool and Full Q alone achieve average success rates of 55.04\% and 53.08\% across the four tasks. Among fusion variants, early input fusion achieves the lowest average success rate of 53.73\%, while fusion after separate projections (early proj.) reaches 57.35\%, with gains varying across tasks. A wider early proj. with a first hidden layer of 512 units, matching the combined width of our late fusion, achieves 58.52\%. Our design delays fusion until the second hidden layer, allowing each branch to process its readout with the control context before integration. It achieves the highest average success rate of 61.84\%, outperforming both individual readouts and all early-fusion variants. These results highlight the importance of conditioning each readout on the control context before fusion.

\begin{figure}[t]
    \centering
    \includegraphics[width=\columnwidth]{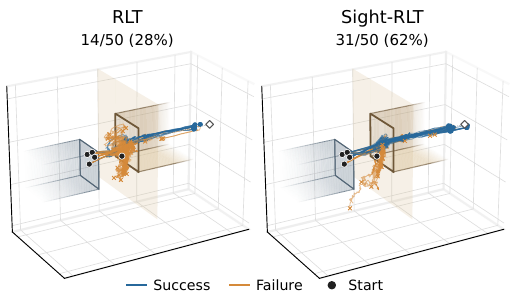}
    \caption{\textbf{Recovery from large lateral offsets.} We select the 5 seeds with the largest lateral offsets at handoff from the same set of 100 evaluation seeds, with 10 rollouts per seed using the best checkpoint of each method. Blue and orange indicate success and failure rollouts. Black dots mark handoff starts.}
    \label{fig:recovery_trajectories}
\end{figure}

\paragraph{Recovery from Large Lateral Offsets.}
To better understand why Sight-RLT works, we examine recovery behavior from handoff states with large lateral offsets on PEG. As shown in Fig.~\ref{fig:recovery_trajectories}, Sight-RLT produces more concentrated trajectories with fewer lateral deviations, while the remaining failures mainly involve downward drift, consistent with the effect of gravity. Sight-RLT achieves 62\% success, compared with 28\% for RLT, across repeated rollouts from five challenging evaluation seeds. These results demonstrate more reliable recovery across multiple initial conditions and repeated rollouts.

More experiments are shown in the Appendix~\ref{app:additional_exp}.
\section{Conclusion}
\label{sec:conclu}

In this paper, we proposed Sight-RLT for lightweight online reinforcement learning with frozen VLA features. Our results show that the mean responses of the original VLA channels provide an effective readout without additional readout training. Sight-RLT complements this global readout with Action-Q, which uses action supervision to emphasize local cues that pooling can dilute. Context-conditioned late fusion enables the actor and critics to integrate both readouts for control. Evaluations on ManiSkill-Fine, additional ManiSkill tasks, and real-world manipulation validate our approach. These findings highlight the importance of extracting control-relevant information from frozen VLA features and integrating it effectively for online control.

\section*{LLM Usage Statement}
We used ChatGPT and Gemini to improve the phrasing and grammar of the manuscript, and Codex to assist with debugging and modifying code during the experiments. All content is authentic, and the final wording and the effectiveness of the code and results have been checked by us.
{
    \small
    \bibliographystyle{ieeenat_fullname}
    \bibliography{main}

@String(CVPR= {IEEE Conf. Comput. Vis. Pattern Recog.})

@String(CVPR  = {CVPR})

@article{brohan2022rt,
  title={Rt-1: Robotics transformer for real-world control at scale},
  author={Brohan, Anthony and Brown, Noah and Carbajal, Justice and Chebotar, Yevgen and Dabis, Joseph and Finn, Chelsea and Gopalakrishnan, Keerthana and Hausman, Karol and Herzog, Alex and Hsu, Jasmine and others},
  journal={arXiv preprint arXiv:2212.06817},
  year={2022}
}

@article{team2024octo,
  title={Octo: An open-source generalist robot policy},
  author={Team, Octo Model and Ghosh, Dibya and Walke, Homer and Pertsch, Karl and Black, Kevin and Mees, Oier and Dasari, Sudeep and Hejna, Joey and Kreiman, Tobias and Xu, Charles and others},
  journal={arXiv preprint arXiv:2405.12213},
  year={2024}
}

@inproceedings{liu2025rdt,
  title={Rdt-1b: a diffusion foundation model for bimanual manipulation},
  author={Liu, Songming and Wu, Lingxuan and Li, Bangguo and Tan, Hengkai and Chen, Huayu and Wang, Zhengyi and Xu, Ke and Su, Hang and Zhu, Jun},
  booktitle={International Conference on Learning Representations},
  volume={2025},
  pages={29982--30009},
  year={2025}
}

@article{brohan2023rt,
  title={Rt-2: Vision-language-action models transfer web knowledge to robotic control},
  author={Brohan, Anthony and Brown, Noah and Carbajal, Justice and Chebotar, Yevgen and Chen, Xi and Choromanski, Krzysztof and Ding, Tianli and Driess, Danny and Dubey, Avinava and Finn, Chelsea and others},
  journal={arXiv preprint arXiv:2307.15818},
  year={2023}
}

@article{kim2024openvla,
  title={Openvla: An open-source vision-language-action model},
  author={Kim, Moo Jin and Pertsch, Karl and Karamcheti, Siddharth and Xiao, Ted and Balakrishna, Ashwin and Nair, Suraj and Rafailov, Rafael and Foster, Ethan and Lam, Grace and Sanketi, Pannag and others},
  journal={arXiv preprint arXiv:2406.09246},
  year={2024}
}

@inproceedings{szot2025multimodal,
  title={From multimodal llms to generalist embodied agents: Methods and lessons},
  author={Szot, Andrew and Mazoure, Bogdan and Attia, Omar and Timofeev, Aleksei and Agrawal, Harsh and Hjelm, Devon and Gan, Zhe and Kira, Zsolt and Toshev, Alexander},
  booktitle={2025 IEEE/CVF Conference on Computer Vision and Pattern Recognition (CVPR)},
  pages={10644--10655},
  year={2025},
  organization={IEEE}
}

@article{black2024pi_0,
  title={{$\pi_0$}: A Vision-Language-Action Flow Model for General Robot Control},
  author={Black, Kevin and Brown, Noah and Driess, Danny and Esmail, Adnan and Equi, Michael and Finn, Chelsea and Fusai, Niccolo and Groom, Lachy and Hausman, Karol and Ichter, Brian and others},
  journal={arXiv preprint arXiv:2410.24164},
  year={2024}
}

@article{intelligence2025pi05,
  title={{$\pi_{0.5}$}: a Vision-Language-Action Model with Open-World Generalization},
  author={Intelligence, Physical and Black, Kevin and Brown, Noah and Darpinian, James and Dhabalia, Karan and Driess, Danny and Esmail, Adnan and Equi, Michael and Finn, Chelsea and Fusai, Niccolo and others},
  journal={arXiv preprint arXiv:2504.16054},
  year={2025}
}

@article{su2026world,
  title={World guidance: World modeling in condition space for action generation},
  author={Su, Yue and Chen, Sijin and Shi, Haixin and Liu, Mingyu and Zhang, Zhengshen and Huang, Ningyuan and Zhong, Weiheng and Zhu, Zhengbang and Liu, Yuxiao and Liu, Xihui},
  journal={arXiv preprint arXiv:2602.22010},
  year={2026}
}

@article{yu2026beyond,
  title={Beyond Action Residuals: Real-World Robot Policy Steering via Bottleneck Latent Reinforcement Learning},
  author={Yu, Dongjie and Lei, Kun and Jiang, Zhennan and Pan, Jia and Xu, Huazhe},
  journal={arXiv preprint arXiv:2605.19919},
  year={2026}
}

@article{tabbara2026towards,
  title={Towards General Language-Conditioned Latent Safety Filters},
  author={Tabbara, Ihab and Yang, Yuxuan and Sibai, Hussein},
  journal={arXiv preprint arXiv:2608.00315},
  year={2026}
}

@article{chen2025pi_,
  title={{$\pi_{RL}$}: Online RL Fine-tuning for Flow-based Vision-Language-Action Models},
  author={Chen, Kang and Liu, Zhihao and Zhang, Tonghe and Guo, Zhen and Xu, Si and Lin, Hao and Zang, Hongzhi and Li, Xiang and Zhang, Quanlu and Yu, Zhaofei and others},
  journal={arXiv preprint arXiv:2510.25889},
  year={2025}
}

@article{liu2026can,
  title={What can rl bring to vla generalization? an empirical study},
  author={Liu, Jijia and Gao, Feng and Wei, Bingwen and Chen, Xinlei and Liao, Qingmin and Wu, Yi and Yu, Chao and Wang, Yu},
  journal={Advances in Neural Information Processing Systems},
  volume={38},
  pages={97121--97151},
  year={2026}
}

@inproceedings{yuan2025policy,
  title={Policy decorator: Model-agnostic online refinement for large policy model},
  author={Yuan, Xiu and Mu, Tongzhou and Tao, Stone and Fang, Yunhao and Zhang, Zhang and Su, Hao},
  booktitle={International Conference on Learning Representations},
  volume={2025},
  pages={28129--28164},
  year={2025}
}

@inproceedings{xiao2026selfpld,
  title={Self-improving vision-language-action models with data generation via residual rl},
  author={Xiao, Wenli and Lin, Haotian and Peng, Andy and Xue, Haoru and He, Tairan and Luo, Zhengyi and Xie, Yuqi and Hu, Fengyuan and Fan, Jim and Shi, Guanya and others},
  booktitle={International Conference on Learning Representations},
  volume={2026},
  pages={13209--13236},
  year={2026}
}

@article{wagenmaker2025steering,
  title={Steering your diffusion policy with latent space reinforcement learning},
  author={Wagenmaker, Andrew and Nakamoto, Mitsuhiko and Zhang, Yunchu and Park, Seohong and Yagoub, Waleed and Nagabandi, Anusha and Gupta, Abhishek and Levine, Sergey},
  journal={arXiv preprint arXiv:2506.15799},
  year={2025}
}

@article{xu2026rl,
  title={RL Token: Bootstrapping Online RL with Vision-Language-Action Models},
  author={Xu, Charles and Springenberg, Jost Tobias and Equi, Michael and Amin, Ali and Esmail, Adnan and Levine, Sergey and Ke, Liyiming},
  journal={arXiv preprint arXiv:2604.23073},
  year={2026}
}

@article{chen2025conrft,
  title={Conrft: A reinforced fine-tuning method for vla models via consistency policy},
  author={Chen, Yuhui and Tian, Shuai and Liu, Shugao and Zhou, Yingting and Li, Haoran and Zhao, Dongbin},
  journal={arXiv preprint arXiv:2502.05450},
  year={2025}
}

@inproceedings{
fu2026stablevla,
title={Stable{VLA}: Towards Robust Vision-Language-Action Models without Extra Data},
author={YIYANG FU and Chubin Zhang and Shukai Gong and Yufan Deng and Kaiwei Sun and Qiyang Min and Qibin Hou and Yansong Tang and Jianan Wang and Daquan Zhou},
booktitle={Forty-third International Conference on Machine Learning},
year={2026},
url={https://openreview.net/forum?id=aOSkHBRYUJ}
}

@misc{tishby2000informationbottleneckmethod,
      title={The information bottleneck method}, 
      author={Naftali Tishby and Fernando C. Pereira and William Bialek},
      year={2000},
      eprint={physics/0004057},
      archivePrefix={arXiv},
      primaryClass={physics.data-an},
      url={https://arxiv.org/abs/physics/0004057}, 
}

@article{chi2025diffusion,
  title={Diffusion policy: Visuomotor policy learning via action diffusion},
  author={Chi, Cheng and Xu, Zhenjia and Feng, Siyuan and Cousineau, Eric and Du, Yilun and Burchfiel, Benjamin and Tedrake, Russ and Song, Shuran},
  journal={The International Journal of Robotics Research},
  volume={44},
  number={10-11},
  pages={1684--1704},
  year={2025},
  publisher={Sage Publications Sage UK: London, England}
}

@article{shi2026diversity,
  title={Is diversity all you need for scalable robotic manipulation?},
  author={Shi, Modi and Chen, Li and Chen, Jin and Lu, Yuxiang and Liu, Chiming and Ren, Guanghui and Luo, Ping and Huang, Di and Yao, Maoqing and Li, Hongyang},
  journal={IEEE Transactions on Robotics},
  year={2026},
  publisher={IEEE}
}

@article{xu2025stare,
  title={Stare-vla: Progressive stage-aware reinforcement for fine-tuning vision-language-action models},
  author={Xu, Feng and Zhai, Guangyao and Kong, Xin and Fu, Tingzhong and Gordon, Daniel FN and An, Xueli and Busam, Benjamin},
  journal={arXiv preprint arXiv:2512.05107},
  year={2025}
}

@article{sun2026maniparena,
  title={Maniparena: Comprehensive real-world evaluation of reasoning-oriented generalist robot manipulation},
  author={Sun, Yu and Cao, Meng and Ping, Yang and Zhang, Kaidong and Chen, Qingxuan and Xu, Rongtao and Ruan, Liangwang and Chen, Xuecheng and Liu, Dongxiu and Yan, Yunxiao and others},
  journal={arXiv preprint arXiv:2603.28545},
  year={2026}
}

@article{li2024evaluating,
  title={Evaluating real-world robot manipulation policies in simulation},
  author={Li, Xuanlin and Hsu, Kyle and Gu, Jiayuan and Pertsch, Karl and Mees, Oier and Walke, Homer Rich and Fu, Chuyuan and Lunawat, Ishikaa and Sieh, Isabel and Kirmani, Sean and others},
  journal={arXiv preprint arXiv:2405.05941},
  year={2024}
}

@article{choi2026vla,
  title={vla-eval: A Unified Evaluation Harness for Vision-Language-Action Models},
  author={Choi, Suhwan and Lee, Yunsung and Park, Yubeen and Kim, Chris Dongjoo and Krishna, Ranjay and Fox, Dieter and Yu, Youngjae},
  journal={arXiv preprint arXiv:2603.13966},
  year={2026}
}

@article{jiang2026we,
  title={What Are We Actually Benchmarking in Robot Manipulation?},
  author={Jiang, Tianchong and Tan, Xiangshan and Wheeler, Samuel and Sun, Luzhe and Ayalew, Tewodros W and Walter, Matthew},
  journal={arXiv preprint arXiv:2606.04233},
  year={2026}
}

@article{luo2025precise,
  title={Precise and dexterous robotic manipulation via human-in-the-loop reinforcement learning},
  author={Luo, Jianlan and Xu, Charles and Wu, Jeffrey and Levine, Sergey},
  journal={Science Robotics},
  volume={10},
  number={105},
  pages={eads5033},
  year={2025},
  publisher={American Association for the Advancement of Science}
}

@article{intelligence2025pi06,
  title={$\pi^{*}_{0.6}$: a VLA That Learns From Experience},
  author={Intelligence, Physical and Amin, Ali and Aniceto, Raichelle and Balakrishna, Ashwin and Black, Kevin and Conley, Ken and Connors, Grace and Darpinian, James and Dhabalia, Karan and DiCarlo, Jared and others},
  journal={arXiv preprint arXiv:2511.14759},
  year={2025}
}

@article{guo2026sparr,
  title={SPARR: Simulation-based Policies with Asymmetric Real-world Residuals for Assembly},
  author={Guo, Yijie and Akinola, Iretiayo and Johannsmeier, Lars and Hadfield, Hugo and Gupta, Abhishek and Narang, Yashraj},
  journal={arXiv preprint arXiv:2602.23253},
  year={2026}
}

@inproceedings{tang2024automate,
  title={AutoMate: Specialist and Generalist Assembly Policies over Diverse Geometries.},
  author={Tang, Bingjie and Akinola, Iretiayo and Xu, Jie and Wen, Bowen and Handa, Ankur and Van Wyk, Karl and Fox, Dieter and Sukhatme, Gaurav S and Ramos, Fabio and Narang, Yashraj},
  booktitle={Robotics: Science and Systems},
  volume={1},
  year={2024}
}

@article{tang2023industreal,
  title={Industreal: Transferring contact-rich assembly tasks from simulation to reality},
  author={Tang, Bingjie and Lin, Michael A and Akinola, Iretiayo and Handa, Ankur and Sukhatme, Gaurav S and Ramos, Fabio and Fox, Dieter and Narang, Yashraj},
  journal={arXiv preprint arXiv:2305.17110},
  year={2023}
}

@article{hansen2022modem,
  title={Modem: Accelerating visual model-based reinforcement learning with demonstrations},
  author={Hansen, Nicklas and Lin, Yixin and Su, Hao and Wang, Xiaolong and Kumar, Vikash and Rajeswaran, Aravind},
  journal={arXiv preprint arXiv:2212.05698},
  year={2022}
}

@article{azulay2025visuotactile,
  title={Visuotactile-based learning for insertion with compliant hands},
  author={Azulay, Osher and Ramesh, Dhruv Metha and Curtis, Nimrod and Sintov, Avishai},
  journal={IEEE Robotics and Automation Letters},
  volume={10},
  number={4},
  pages={4053--4060},
  year={2025},
  publisher={IEEE}
}

@inproceedings{fuchioka2024robotic,
  title={Robotic object insertion with a soft wrist through sim-to-real privileged training},
  author={Fuchioka, Yuni and Beltran-Hernandez, Cristian C and Nguyen, Hai and Hamaya, Masashi},
  booktitle={2024 IEEE/RSJ International Conference on Intelligent Robots and Systems (IROS)},
  pages={9159--9166},
  year={2024},
  organization={IEEE}
}

@inproceedings{johannink2019residual,
  title={Residual reinforcement learning for robot control},
  author={Johannink, Tobias and Bahl, Shikhar and Nair, Ashvin and Luo, Jianlan and Kumar, Avinash and Loskyll, Matthias and Ojea, Juan Aparicio and Solowjow, Eugen and Levine, Sergey},
  booktitle={2019 international conference on robotics and automation (ICRA)},
  pages={6023--6029},
  year={2019},
  organization={IEEE}
}

@article{silver2018residual,
  title={Residual policy learning},
  author={Silver, Tom and Allen, Kelsey and Tenenbaum, Josh and Kaelbling, Leslie},
  journal={arXiv preprint arXiv:1812.06298},
  year={2018}
}

@inproceedings{li2026simplevla,
  title={Simplevla-rl: Scaling vla training via reinforcement learning},
  author={Li, Haozhan and Zuo, Yuxin and Yu, Jiale and Zhang, Yuhao and Zhaohui, Yang and Zhang, Kaiyan and Zhu, Xuekai and Zhang, Yuchen and Chen, Tianxing and Cui, Ganqu and others},
  booktitle={International Conference on Learning Representations},
  volume={2026},
  pages={125846--125869},
  year={2026}
}

@article{lu2025vla,
  title={Vla-rl: Towards masterful and general robotic manipulation with scalable reinforcement learning},
  author={Lu, Guanxing and Guo, Wenkai and Zhang, Chubin and Zhou, Yuheng and Jiang, Haonan and Gao, Zifeng and Tang, Yansong and Wang, Ziwei},
  journal={arXiv preprint arXiv:2505.18719},
  year={2025}
}

@inproceedings{guo2025improving,
  title={Improving vision-language-action model with online reinforcement learning},
  author={Guo, Yanjiang and Zhang, Jianke and Chen, Xiaoyu and Ji, Xiang and Wang, Yen-Jen and Hu, Yucheng and Chen, Jianyu},
  booktitle={2025 IEEE International Conference on Robotics and Automation (ICRA)},
  pages={15665--15672},
  year={2025},
  organization={IEEE}
}

@inproceedings{luo2024serl,
  title={Serl: A software suite for sample-efficient robotic reinforcement learning},
  author={Luo, Jianlan and Hu, Zheyuan and Xu, Charles and Tan, You Liang and Berg, Jacob and Sharma, Archit and Schaal, Stefan and Finn, Chelsea and Gupta, Abhishek and Levine, Sergey},
  booktitle={2024 IEEE International Conference on Robotics and Automation (ICRA)},
  pages={16961--16969},
  year={2024},
  organization={IEEE}
}

@article{akinola2025tacsl,
  title={Tacsl: A library for visuotactile sensor simulation and learning},
  author={Akinola, Iretiayo and Xu, Jie and Carius, Jan and Fox, Dieter and Narang, Yashraj},
  journal={IEEE Transactions on Robotics},
  volume={41},
  pages={2645--2661},
  year={2025},
  publisher={IEEE}
}

@article{noseworthy2025forge,
  title={Forge: Force-guided exploration for robust contact-rich manipulation under uncertainty},
  author={Noseworthy, Michael and Tang, Bingjie and Wen, Bowen and Handa, Ankur and Kessens, Chad and Roy, Nicholas and Fox, Dieter and Ramos, Fabio and Narang, Yashraj and Akinola, Iretiayo},
  journal={IEEE Robotics and Automation Letters},
  volume={10},
  number={5},
  pages={4436--4443},
  year={2025},
  publisher={IEEE}
}

@article{narang2022factory,
  title={Factory: Fast contact for robotic assembly},
  author={Narang, Yashraj and Storey, Kier and Akinola, Iretiayo and Macklin, Miles and Reist, Philipp and Wawrzyniak, Lukasz and Guo, Yunrong and Moravanszky, Adam and State, Gavriel and Lu, Michelle and others},
  journal={arXiv preprint arXiv:2205.03532},
  year={2022}
}

@inproceedings{hewitt-liang-2019-designing,
    title = "Designing and Interpreting Probes with Control Tasks",
    author = "Hewitt, John  and
      Liang, Percy",
    editor = "Inui, Kentaro  and
      Jiang, Jing  and
      Ng, Vincent  and
      Wan, Xiaojun",
    booktitle = "Proceedings of the 2019 Conference on Empirical Methods in Natural Language Processing and the 9th International Joint Conference on Natural Language Processing ({EMNLP}-{IJCNLP})",
    month = nov,
    year = "2019",
    address = "Hong Kong, China",
    publisher = "Association for Computational Linguistics",
    url = "https://aclanthology.org/D19-1275/",
    doi = "10.18653/v1/D19-1275",
    pages = "2733--2743"
}

@InProceedings{El_Banani_2024_CVPR,
    author    = {El Banani, Mohamed and Raj, Amit and Maninis, Kevis-Kokitsi and Kar, Abhishek and Li, Yuanzhen and Rubinstein, Michael and Sun, Deqing and Guibas, Leonidas and Johnson, Justin and Jampani, Varun},
    title     = {Probing the 3D Awareness of Visual Foundation Models},
    booktitle = {Proceedings of the IEEE/CVF Conference on Computer Vision and Pattern Recognition (CVPR)},
    month     = {June},
    year      = {2024},
    pages     = {21795-21806}
}

@article{ma2024imagenet3d,
  title={Imagenet3d: Towards general-purpose object-level 3d understanding},
  author={Ma, Wufei and Zhang, Guofeng and Liu, Qihao and Zeng, Guanning and Kortylewski, Adam and Liu, Yaoyao and Yuille, Alan},
  journal={Advances in neural information processing systems},
  volume={37},
  pages={96127--96149},
  year={2024}
}

@article{oquab2023dinov2,
  title={Dinov2: Learning robust visual features without supervision},
  author={Oquab, Maxime and Darcet, Timoth{\'e}e and Moutakanni, Th{\'e}o and Vo, Huy and Szafraniec, Marc and Khalidov, Vasil and Fernandez, Pierre and Haziza, Daniel and Massa, Francisco and El-Nouby, Alaaeldin and others},
  journal={arXiv preprint arXiv:2304.07193},
  year={2023}
}

@inproceedings{jaegle2021perceiver,
  title={Perceiver: General perception with iterative attention},
  author={Jaegle, Andrew and Gimeno, Felix and Brock, Andy and Vinyals, Oriol and Zisserman, Andrew and Carreira, Joao},
  booktitle={International conference on machine learning},
  pages={4651--4664},
  year={2021},
  organization={PMLR}
}

@inproceedings{li2023blip,
  title={Blip-2: Bootstrapping language-image pre-training with frozen image encoders and large language models},
  author={Li, Junnan and Li, Dongxu and Savarese, Silvio and Hoi, Steven},
  booktitle={International conference on machine learning},
  pages={19730--19742},
  year={2023},
  organization={PmLR}
}

@article{majumdar2023we,
  title={Where are we in the search for an artificial visual cortex for embodied intelligence?},
  author={Majumdar, Arjun and Yadav, Karmesh and Arnaud, Sergio and Ma, Jason and Chen, Claire and Silwal, Sneha and Jain, Aryan and Berges, Vincent-Pierre and Wu, Tingfan and Vakil, Jay and others},
  journal={Advances in Neural Information Processing Systems},
  volume={36},
  pages={655--677},
  year={2023}
}

@article{zhan2025e0,
  title={E0: Enhancing generalization and fine-grained control in vla models via tweedie discrete diffusion},
  author={Zhan, Zhihao and Zhou, Jiaying and Zhang, Likui and Lv, Qinhan and Liu, Hao and Zhang, Jusheng and Li, Weizheng and Chen, Ziliang and Chen, Tianshui and Zhai, Ruifeng and others},
  journal={arXiv preprint arXiv:2511.21542},
  year={2025}
}

@article{pertsch2025fast,
  title={Fast: Efficient action tokenization for vision-language-action models},
  author={Pertsch, Karl and Stachowicz, Kyle and Ichter, Brian and Driess, Danny and Nair, Suraj and Vuong, Quan and Mees, Oier and Finn, Chelsea and Levine, Sergey},
  journal={arXiv preprint arXiv:2501.09747},
  year={2025}
}

@inproceedings{song2026learning,
  title={Learning physics from pretrained video models: A multimodal continuous and sequential world interaction models for robotic manipulation},
  author={Song, Zijian and Li, Qichang and Qin, Sihan and Chen, Yuhao and Chen, Tianshui and Lin, Liang and Wang, Guangrun},
  booktitle={Proceedings of the 2026 International Conference on Multimedia Retrieval},
  pages={758--767},
  year={2026}
}

@inproceedings{
kim2026contrastive,
title={Contrastive Representation Regularization for Vision-Language-Action Models},
author={Taeyoung Kim and Jimin Lee and Myungkyu Koo and Dongyoung Kim and Kyungmin Lee and Changyeon Kim and Younggyo Seo and Jinwoo Shin},
booktitle={Forty-third International Conference on Machine Learning},
year={2026},
url={https://openreview.net/forum?id=cyIUoRizkW}
}

@InProceedings{pmlr-v306-liu26bl,
  title = 	 {{LARA}: Latent Action Representation Alignment for Vision-Language-Action Models},
  author =       {Liu, Mengya and Jia, Baoxiong and Huang, Jiangyong and Zhang, Jingze and Huang, Siyuan},
  booktitle = 	 {Proceedings of the 43rd International Conference on Machine Learning},
  pages = 	 {76855--76870},
  year = 	 {2026},
  editor = 	 {Zhang, Tong and Dudik, Miroslav and Jaggi, Martin and Agarwal, Alekh and Li, Sharon and Schuurmans, Dale and Zhu, Jerry and Berkenkamp, Felix and Dong, Hanze and Bietti, Alberto},
  volume = 	 {306},
  series = 	 {Proceedings of Machine Learning Research},
  month = 	 {06--11 Jul},
  publisher =    {PMLR},
  url = 	 {https://proceedings.mlr.press/v306/liu26bl.html}
}

@article{wang2019boosting,
  title={Boosting soft actor-critic: Emphasizing recent experience without forgetting the past},
  author={Wang, Che and Ross, Keith},
  journal={arXiv preprint arXiv:1906.04009},
  year={2019}
}

@article{huang2026erlt,
  title={eRLT: Efficient VLA Reinforcement Learning via Action-Relevant Token Routing},
  author={Huang, Dehao and Liu, Jianbang and Gao, Jianpan and Tang, Chao and Cen, Zilang and Dan, Zedong and Wang, Jiaheng and Li, Tingguang and Wang, Yue and Zhang, Hong},
  journal={arXiv preprint arXiv:2610.00913},
  year={2026}
}

@article{ji2026action,
  title={Action QFormer: Structured Representation Shaping under Action Supervision in Vision-Language-Action Models},
  author={Ji, Yufeng and Tang, Wenhao and Niu, Haoyi and Sreenath, Koushil and Wu, Yi and Li, Zhongyu},
  journal={arXiv preprint arXiv:2607.14635},
  year={2026}
}
}

\clearpage
\setcounter{page}{1}
\maketitlesupplementary

\begin{figure}[t]
    \centering
    \includegraphics[width=\linewidth]{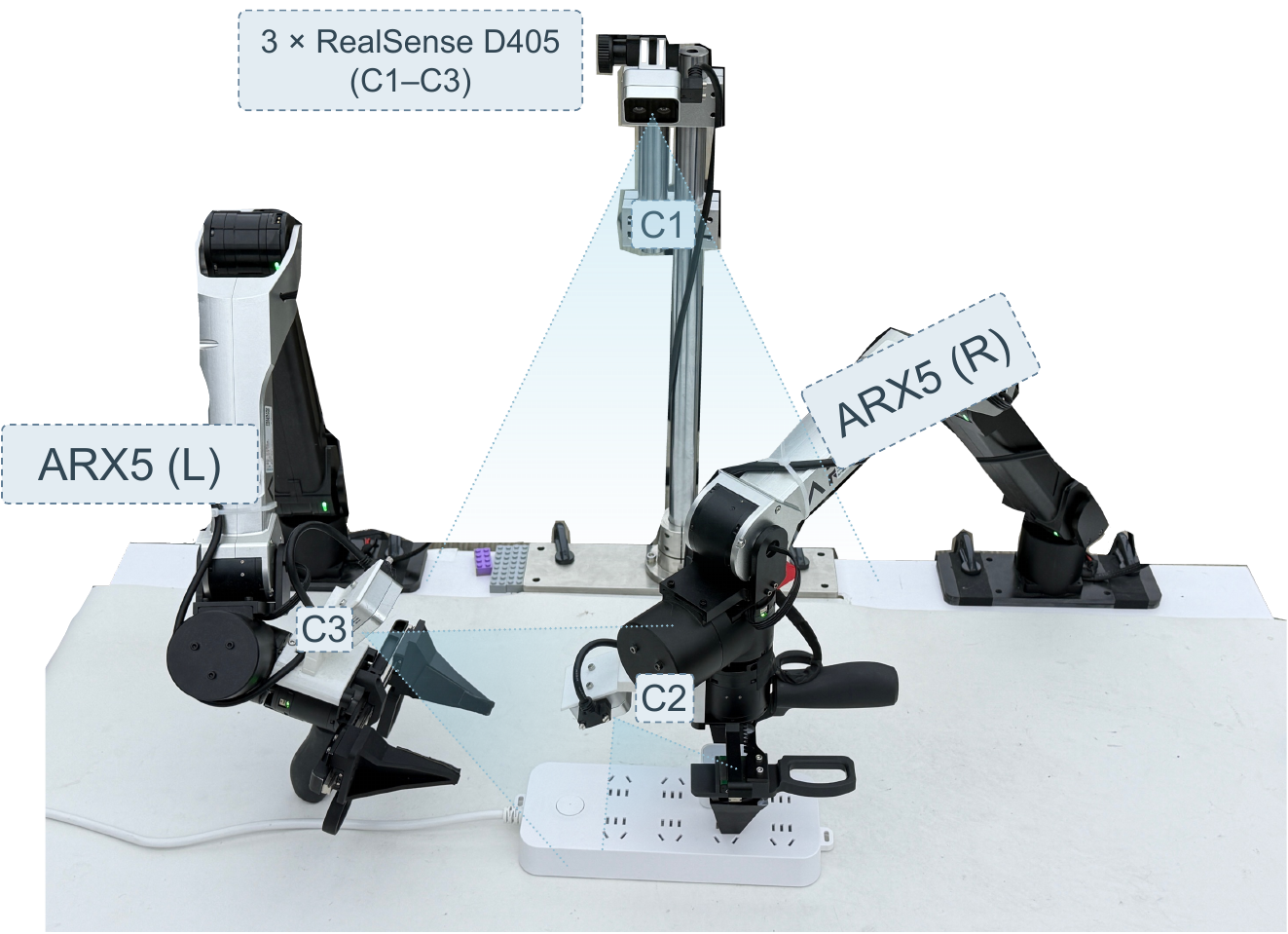}
    \caption{Real-world experimental setup with two ARX5 robot arms and three Intel RealSense D405 cameras: an external camera (C1), a right wrist camera (C2), and a left wrist camera (C3).}
    \label{fig:real_setup}
\end{figure}

\section{Theoretical Analysis}
\subsection{Prediction Error Decomposition}
\label{app:shared_readouts}

We consider fixed readout mappings and trained predictors under a common evaluation distribution. All expectations are taken over the joint distribution of $(z^{\mathrm{pool}},z^{\mathrm{q}},c,Y)$, where $c$ is the control context and $Y$ is the prediction target. Let $z_i$ denote one readout and $z_j$ the other. Define $U_i=(z_i,c)$ and $U_{\mathrm{f}}=(z_i,z_j,c)$. For $k\in\{i,\mathrm{f}\}$, define
\begin{equation}
\begin{aligned}
m_k(U_k)&=\mathbb{E}[Y\mid U_k],\\
B_k&=\mathbb{E}\|Y-m_k(U_k)\|^2,\\
R_k&=\mathbb{E}\|Y-\hat f_k(U_k)\|^2,
\end{aligned}
\end{equation}
where $\hat f_k$ is the trained predictor and $m_k$ is the conditional mean predictor. Assume $\mathbb{E}\|Y\|^2<\infty$ and $R_k<\infty$.

Since $\mathbb{E}[Y-m_k(U_k)\mid U_k]=0$, the cross term in the squared-error expansion vanishes, giving
\begin{equation}
R_k=B_k+\mathbb{E}\|\hat f_k(U_k)-m_k(U_k)\|^2.
\end{equation}
This identity holds for any predictor with finite risk based on $U_k$, so $B_k$ is the Bayes risk, attained by $m_k$. The corresponding excess risk is
\begin{equation}
\mathcal{E}_k=R_k-B_k=\mathbb{E}\|\hat f_k(U_k)-m_k(U_k)\|^2\geq0.
\end{equation}

Since $U_i$ is determined by $U_{\mathrm{f}}$, the difference $m_{\mathrm{f}}(U_{\mathrm{f}})-m_i(U_i)$ is a function of $U_{\mathrm{f}}$. It is therefore orthogonal to the residual $Y-m_{\mathrm{f}}(U_{\mathrm{f}})$, whose conditional mean given $U_{\mathrm{f}}$ is zero. Expanding $B_i$ gives
\begin{equation}
B_i=B_{\mathrm{f}}+\mathbb{E}\|m_{\mathrm{f}}(U_{\mathrm{f}})-m_i(U_i)\|^2.
\end{equation}
Thus, the reduction in Bayes risk is
\begin{equation}
\Delta_i=B_i-B_{\mathrm{f}}
=\mathbb{E}\|m_{\mathrm{f}}(U_{\mathrm{f}})-m_i(U_i)\|^2\geq0.
\end{equation}
Subtracting the two risk decompositions gives
\begin{equation}
R_i-R_{\mathrm{f}}=\Delta_i+\mathcal{E}_i-\mathcal{E}_{\mathrm{f}}.
\end{equation}
Hence, $R_{\mathrm f}<R_i$ if and only if $\Delta_i>\mathcal{E}_{\mathrm f}-\mathcal{E}_i$. Under the same evaluation distribution, fusion architectures that receive the same $U_{\mathrm f}$ share the same Bayes risk $B_{\mathrm f}$. Any difference in their prediction risks therefore equals the difference in their excess risks.

Furthermore, if $I(Y;z_j\mid z_i,c)=0$, then $Y$ and $z_j$ are conditionally independent given $(z_i,c)$. Consequently,
\begin{equation}
\mathbb{E}[Y\mid z_i,z_j,c]
=
\mathbb{E}[Y\mid z_i,c]
\quad\text{almost surely},
\end{equation}
which implies $\Delta_i=0$. The converse need not hold, since the conditional distributions may differ while their means remain equal.

\section{Additional Experiments}
\label{app:additional_exp}

\subsection{Detailed Benchmark Results}
\label{app:pub_maniskill}
Following prior work~\cite{liu2025rdt,szot2025multimodal,zhan2025e0}, we evaluate on five ManiSkill tasks, including PegInsertionSide, PickCube, StackCube, PlugCharger, and PushCube, covering picking, pushing, stacking, and precision insertion. Table~\ref{tab:pub_results} provides the full results corresponding to Table~\ref{tab:pub_results_main}, including standard deviations and additional SFT baselines. The abbreviated task names Insert, Pick, Stack, Plug, and Push in Table~\ref{tab:pub_results_main} correspond to these tasks. For ManiSkill-Fine suite, Table~\ref{tab:custom-tasks-main-std} reports the results from Table~\ref{tab:custom-tasks-main} with standard deviations across training seeds.

RL4VLA and StARe-IPI use OpenVLA-7B as base, whereas our evaluations of PD, PLD, RLT, and Sight-RLT use $\pi_{0.5}$. The externally reported results are included for reference and should be interpreted in light of differences in model backbones and experimental settings.

The $\pi_{0.5}$ base policy already achieves high success rates on PickCube, StackCube, and PushCube, leaving limited room for further improvement. In contrast, its low initial success rate on PlugCharger limits successful feedback under sparse rewards. Sight-RLT improves over RLT on both PegInsertionSide and PlugCharger and achieves the highest average success rate among the methods evaluated on all five tasks in Table~\ref{tab:pub_results}.

\begin{table*}[t]
\centering
\caption{Detailed success rates (\%) on ManiSkill tasks.}
\label{tab:pub_results}
\small
\begin{tabular}{@{\extracolsep{\fill}}lcccccc@{}}
\toprule
Method & \shortstack{PegInsertionSide} & PickCube & StackCube & PlugCharger & PushCube & Overall \\
\midrule
\multicolumn{7}{@{}l}{\textit{SFT baselines}} \\
OpenVLA~\cite{kim2024openvla} & $0.00$  & $8.00$  & $8.00$  & $0.00$ & $8.00$   & $4.80$ \\
Octo~\cite{team2024octo}   & $0.00$  & $0.00$  & $0.00$  & $0.00$ & $0.00$   & $0.00$ \\
Diffusion Policy~\cite{chi2025diffusion}       & $0.00$  & $40.00$ & $80.00$ & $0.00$ & $88.00$  & $41.60$ \\
RDT~\cite{liu2025rdt}   & $13.20$ & $77.20$ & $74.00$ & $1.20$ & $100.00$ & $53.12$ \\
RDT-AWB~\cite{shi2026diversity}       & $12.00$           & $86.00$           & $90.00$           & $3.00$           & $100.00$           & $58.20$ \\
GEA~\cite{szot2025multimodal}   & $0.00$            & $12.00$           & $4.00$            & $0.00$           & $52.00$            & $13.60$ \\
PhysGen~\cite{song2026learning} & -- & $73.00$ & $48.00$ & -- & $100.00$ & -- \\
$\pi_0$~\cite{black2024pi_0} & $4.00$ & $60.00$ & $48.00$ & $0.00$ & $100.00$ & $42.40$ \\
$\pi_0$-FAST~\cite{pertsch2025fast} & $0.00$ & $80.00$ & $52.00$ & $0.00$ & $92.00$ & $44.80$ \\
$\mathcal{E}_0$~\cite{zhan2025e0} & $24.00$ & $76.00$ & $72.00$ & $4.00$ & $100.00$ & $55.20$ \\
$\pi_{0.5}$~\cite{intelligence2025pi05}       & $20.67{\pm}1.15$ & $89.67{\pm}2.08$ & $95.00{\pm}1.00$ & $5.67{\pm}1.53$  & $100.00{\pm}0.00$ & $62.20$ \\
\midrule
\multicolumn{7}{@{}l}{\textit{RL methods}} \\
RL4VLA~\cite{liu2026can} & -- & -- & $64.00$ & -- & $95.70$ & -- \\
StARe-IPI~\cite{xu2025stare} & -- & -- & $94.30$ & -- & $97.30$ & -- \\
PD~\cite{yuan2025policy} & $24.67{\pm}6.03$ & $94.33{\pm}1.15$ & $96.67{\pm}0.58$ & $13.67{\pm}2.52$ & $100.00{\pm}0.00$ & $65.87$ \\
PLD~\cite{xiao2026selfpld} & $28.67{\pm}2.08$ & $94.67{\pm}1.15$ & $96.33{\pm}0.58$ & $16.00{\pm}2.65$ & $100.00{\pm}0.00$ & $67.13$ \\
RLT~\cite{xu2026rl} & $34.67{\pm}3.51$ & $95.00{\pm}2.00$ & $96.33{\pm}0.58$ & $12.00{\pm}5.20$ & $100.00{\pm}0.00$ & $67.60$ \\
Sight-RLT (Ours) & $40.33{\pm}7.37$ & $96.00{\pm}2.00$ & $96.67{\pm}0.58$ & $16.00{\pm}4.00$ & $100.00{\pm}0.00$ & $69.80$ \\
\bottomrule
\end{tabular}
\end{table*}

\subsection{Comparison with Visual Encoders}

We compare Sight-RLT with DINOv2-L~\cite{oquab2023dinov2} and VC-1-L~\cite{majumdar2023we}, representing two visual pretraining approaches. DINOv2-L learns general-purpose visual features through self-supervised pretraining on images. VC-1-L uses masked autoencoding on egocentric video frames and ImageNet images to learn representations for embodied tasks. All methods share the same RLT pipeline.

As shown in Table~\ref{tab:visual_encoder_comparison}, Sight-RLT achieves the highest average success rate of 61.84\%, exceeding DINOv2-L and VC-1-L by 5.61 and 9.64 percentage points. Sight-RLT performs better on PEG, KIT, and LIFT, while both visual encoder baselines achieve higher success rates on CHARGER. These results support the overall effectiveness of Sight-RLT for online policy improvement, although its advantage varies across tasks.

\begin{table}[htbp]
\centering
\caption{Comparison with visual encoders.}
\label{tab:visual_encoder_comparison}
\setlength{\tabcolsep}{3.5pt}
\begin{tabular}{lccccc}
\toprule
Method & PEG & KIT & LIFT & CHARGER & Avg. \\
\midrule
DINOv2-L & 44.02 & 35.65 & 66.10 & 79.15 & 56.23 \\
VC-1-L~\cite{majumdar2023we} & 38.87 & 30.42 & 61.00 & 78.52 & 52.20 \\
Sight-RLT & 50.90 & 53.95 & 68.20 & 74.30 & \textbf{61.84} \\
\bottomrule
\end{tabular}
\end{table}

\subsection{Readout Input Scopes and Pairing}
\label{app:readout_pairing}

\begin{table}[t]
\centering
\caption{Success rates (\%) for individual readouts with different scopes.}
\label{tab:fusion_scope}

\small
\setlength{\tabcolsep}{3pt}
\begin{tabular}{@{}llccccc@{}}
\toprule
Readout & Scope & Peg & Kit & Lift & Charger & Avg. \\
\midrule
RLT (Original) & Image & 33.62 & 37.72 & 63.30 & 67.63 & 50.57 \\
RLT  & Full & 34.73 & 38.10 & 62.42 & 63.05 & 49.58 \\
Hidden Pooling & Image & 45.87 & 42.30 & 70.85 & 68.60 & 56.90 \\
Hidden Pooling & Full & 43.63 & 43.35 & 66.07 & 67.10 & 55.04 \\
Action-Q & Image & 44.05 & 46.40 & 64.53 & 54.27 & 52.31 \\
Action-Q & Full & 46.52 & 45.87 & 65.63 & 54.30 & 53.08 \\
Sight-RLT & Full & 50.90 & 53.95 & 68.20 & 74.30 & \textbf{61.84} \\
\bottomrule
\end{tabular}
\end{table}

Table~\ref{tab:fusion_scope} compares image-only and full-prefix inputs for each standalone readout. Hidden pooling achieves the highest standalone mean success under both scopes, reaching 56.90\% with image tokens and 55.04\% with the full prefix. RLT also favors image-only inputs, while Action-Q improves from 52.31\% to 53.08\% with the full prefix. Sight-RLT exceeds the strongest standalone configuration by 4.94 percentage points.

\begin{table*}[t]
\centering
\small
\caption{\textbf{Readout pairing and input scope under late fusion.} I and F denote image-only and full-prefix inputs. All pairs use the same late-fusion architecture.}
\label{tab:readout-late-fusion}
\setlength{\tabcolsep}{6pt}
\begin{tabular}{@{}llccccc@{}}
\toprule
Readout I & Readout II & PEG & KIT & LIFT & CHARGER & Avg. \\
\midrule
Hidden Pooling (F) & Action-Q (F) & 50.90 & 53.95 & 68.20 & 74.30 & \textbf{61.84} \\
Hidden Pooling (F) & Action-Q (I) & 47.73 & 53.02 & 66.57 & 68.97 & 59.07 \\
Hidden Pooling (I) & Action-Q (F) & 46.55 & 50.75 & 63.22 & 70.75 & 57.82 \\
Hidden Pooling (I) & Action-Q (I) & 47.85 & 53.62 & 64.65 & 69.45 & 58.89 \\
\midrule
Hidden Pooling (F) & RLT (I) & 30.30 & 31.83 & 61.13 & 45.43 & 42.18 \\
Hidden Pooling (F) & RLT (F) & 29.86 & 28.97 & 62.08 & 51.72 & 43.16 \\
Hidden Pooling (F) & DINOv2-L & 38.61 & 26.44 & 61.64 & 72.47 & 49.79 \\
DINOv2-L & Action-Q (F) & 43.97 & 41.56 & 61.97 & 74.42 & 55.48 \\
\bottomrule
\end{tabular}
\end{table*}

Table~\ref{tab:readout-late-fusion} compares readout pairings under the same late-fusion architecture.  With hidden pooling fixed, Action-Q gives higher mean success than RLT, although both readouts use features from the same frozen VLA. Retaining Action-Q and replacing pooling with DINOv2-L also lowers mean success. We hypothesize that the two readouts benefit from a shared feature source because they summarize it in complementary ways. Pooling preserves global channel means, while action-supervised token weighting can emphasize local cues that averaging dilutes. These cues may contribute to the predictive gain $\Delta_i$ in Eq.~\ref{eq:fusion_gain}.

Although hidden pooling performs best on its own with image-only inputs, full-prefix pooling gives higher mean success with either Action-Q scope. The two full-prefix readouts achieve the highest mean success together. Giving both branches access to the prompt and state tokens alongside the visual tokens may make their summaries easier to combine in the current control context, potentially reducing the excess risk $\mathcal{E}_{\mathrm f}$. We therefore use the full prefix for both readouts in Sight-RLT.

\subsection{Action-Q Architecture}
\label{app:readout_architecture}

Table~\ref{tab:readout_architecture} compares standalone Action-Q architectures across four tasks. A single cross-attention block with scoped queries achieves the highest mean success rate of 53.08\%. Removing the scope constraints lowers the mean to 47.60\%, and adding query self-attention lowers it to 44.69\%. The effect of additional cross-attention layers varies across tasks, but neither deeper variant improves the four-task average. We therefore retain a single scoped cross-attention block.

Table~\ref{tab:action_q_ablation} varies the encoder and supervision of the second readout while keeping hidden pooling and late fusion fixed. Pairing pooling with a reconstruction-trained RLT encoder yields 43.16\% mean success, compared with 55.04\% for pooling alone, indicating that an additional readout does not necessarily improve performance. Changing only the supervision to action prediction raises mean success to 60.28\%, while changing only the encoder to scoped queries yields 59.52\%. Both variants improve on pooling alone. The two designs provide partly overlapping benefits beyond pooling, but together they achieve the highest mean success rate of 61.84\%.

\begin{table*}[t]
\centering
\small
\caption{Action-Q architecture comparison.
The first row is the default Action-Q configuration.}
\label{tab:readout_architecture}
\begin{tabular}{@{}ccc|ccccc@{}}
\hline
Scope & Query self-attn. & Cross layers & PEG & KIT & LIFT & CHARGER & Avg. \\
\hline
\ding{51} & \ding{55} & 1 & $46.52 \pm 2.36$ & $45.87 \pm 2.73$ & $65.63 \pm 2.21$ & $54.30 \pm 8.04$  & $53.08$ \\
\ding{55} & \ding{55} & 1 & $43.14 \pm 2.01$ & $46.94 \pm 4.96$ & $62.94 \pm 2.49$ & $37.39 \pm 9.15$  & $47.60$ \\
\ding{51} & \ding{51} & 1 & $40.44 \pm 2.10$ & $35.92 \pm 10.47$ & $60.00 \pm 5.40$ & $42.39 \pm 5.61$ & $44.69$ \\
\ding{51} & \ding{55} & 2 & $44.36 \pm 3.59$ & $42.31 \pm 9.07$ & $57.17 \pm 6.30$ & $52.03 \pm 6.79$  & $48.97$ \\
\ding{51} & \ding{55} & 3 & $40.72 \pm 1.51$ & $51.25 \pm 5.56$ & $54.69 \pm 5.86$ & $57.06 \pm 12.23$ & $50.93$ \\
\hline
\end{tabular}
\end{table*}

\begin{table*}[t]
\centering
\caption{Action-Q ablation in the fused controller. All variants use
full-prefix features, hidden pooling, and the same late-fusion architecture.
A cross in the first column denotes the RLT encoder, and a cross in the
second denotes reconstruction supervision.}
\label{tab:action_q_ablation}
\small
\begin{tabular}{@{}cc ccccc c@{}}
\toprule
\shortstack{Scoped-query\\encoder} &
\shortstack{Action\\supervision} &
PEG & KIT & LIFT & CHARGER & Avg. & $\Delta$ (pp) \\
\midrule
$\times$     & $\times$     & 29.86 & 28.97 & 62.08 & 51.72 & 43.16 & -- \\
$\times$     & $\checkmark$ & 44.50 & 52.92 & 69.90 & 73.78 & 60.28 & $+17.12$ \\
$\checkmark$ & $\times$     & 47.30 & 51.68 & 67.88 & 71.22 & 59.52 & $+16.36$ \\
$\checkmark$ & $\checkmark$ & 50.90 & 53.95 & 68.20 & 74.30 & \textbf{61.84} & $\mathbf{+18.68}$ \\
\bottomrule
\end{tabular}
\end{table*}

\subsection{Better Motion Plan}
\begin{figure}[htbp]
    \centering
    \includegraphics[width=0.49\linewidth]{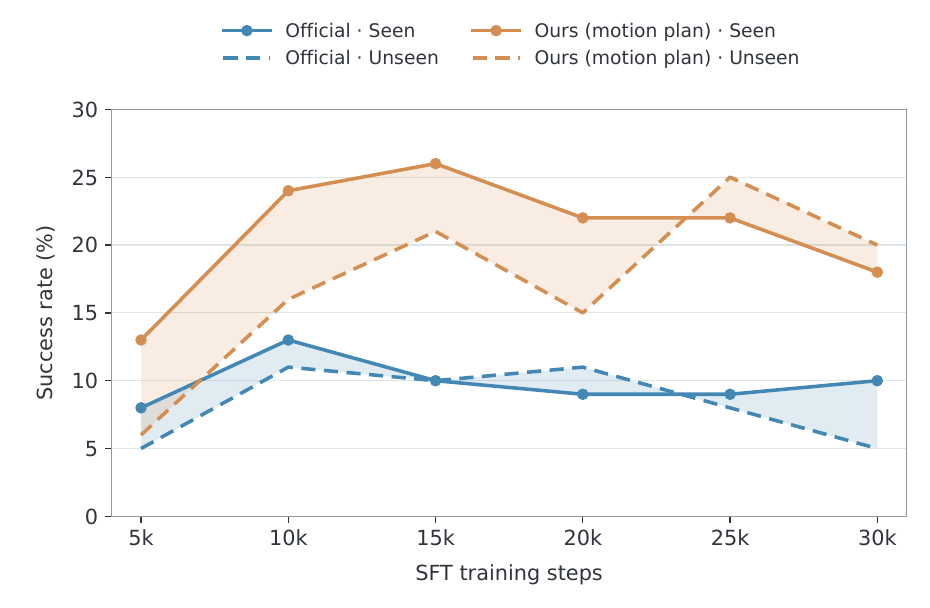}\hfill
    \includegraphics[width=0.49\linewidth]{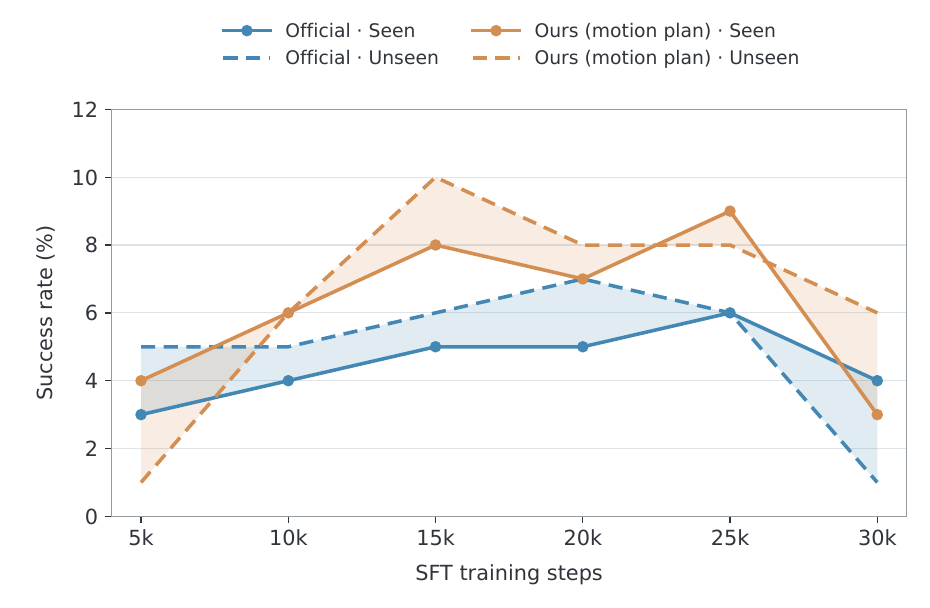}
    \caption{SFT success on PegInsertionSide (left) and PlugCharger (right).}
    \label{fig:collection_sft}
\end{figure}

The original motion planner produces mechanical and rigid trajectories. In our new benchmark, we therefore adjust the motion plans, data collection strategy, and camera views for fine-tuning $\pi_{0.5}$. Our motion plans incorporate behaviors that better resemble human demonstrations collected on real robots, including repeated alignment, different movement speeds across stages, and small positional offsets.

We compare the original and our motion plans through dual-task SFT on the original ManiSkill tasks, PegInsertionSide and PlugCharger, using identical environment, training, and evaluation settings and a collection budget of 1,000 demonstrations per task. As shown in Figure~\ref{fig:collection_sft}, our motion plans improve demonstration quality and downstream SFT performance. We observe that SFT success on PlugCharger remains low, motivating us to add a third side view near the hole in our CHARGER task.

\subsection{Online Success Rate}
\label{app:online-training-dynamics}

\begin{figure*}[t]
  \centering
  \includegraphics[width=\linewidth]{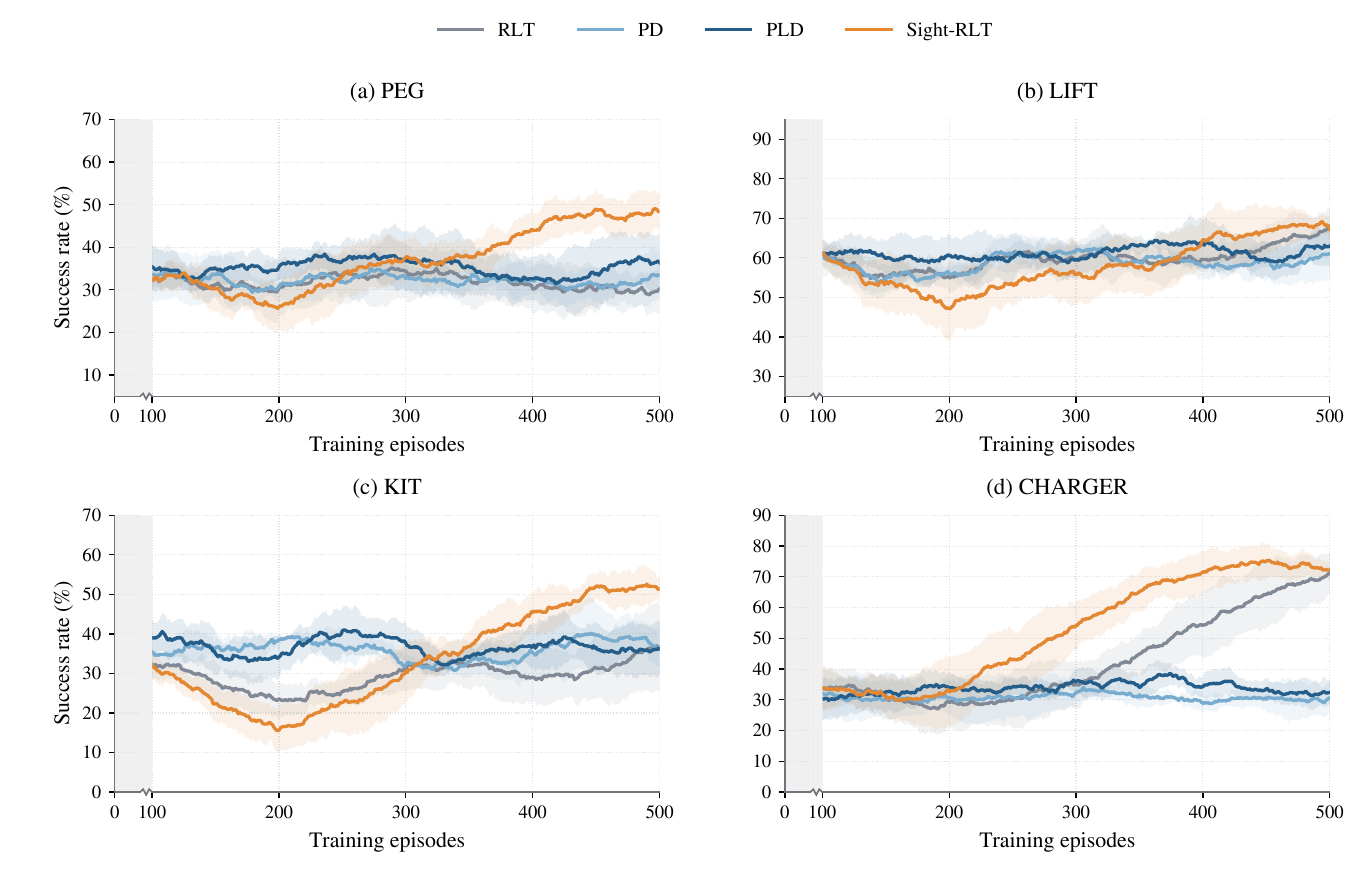}
  \caption{
    Online training success using a 100-episode window.
  }
  \label{fig:online-training-50ep}
\end{figure*}

Figure~\ref{fig:online-training-50ep} shows the online training success rate of RLT, PD, PLD, and Sight-RLT on ManiSkill-Fine. Curves show training-rollout success with exploration. Lines and shading indicate the mean and standard deviation across five training seeds. Final evaluation results are reported in the main results section.

\subsection{Error Recovery Analysis}
\label{app:error_recovery}

\begin{figure*}[t]
    \centering
    \begin{subfigure}[t]{\textwidth}
        \centering
        \includegraphics[width=\linewidth]{
            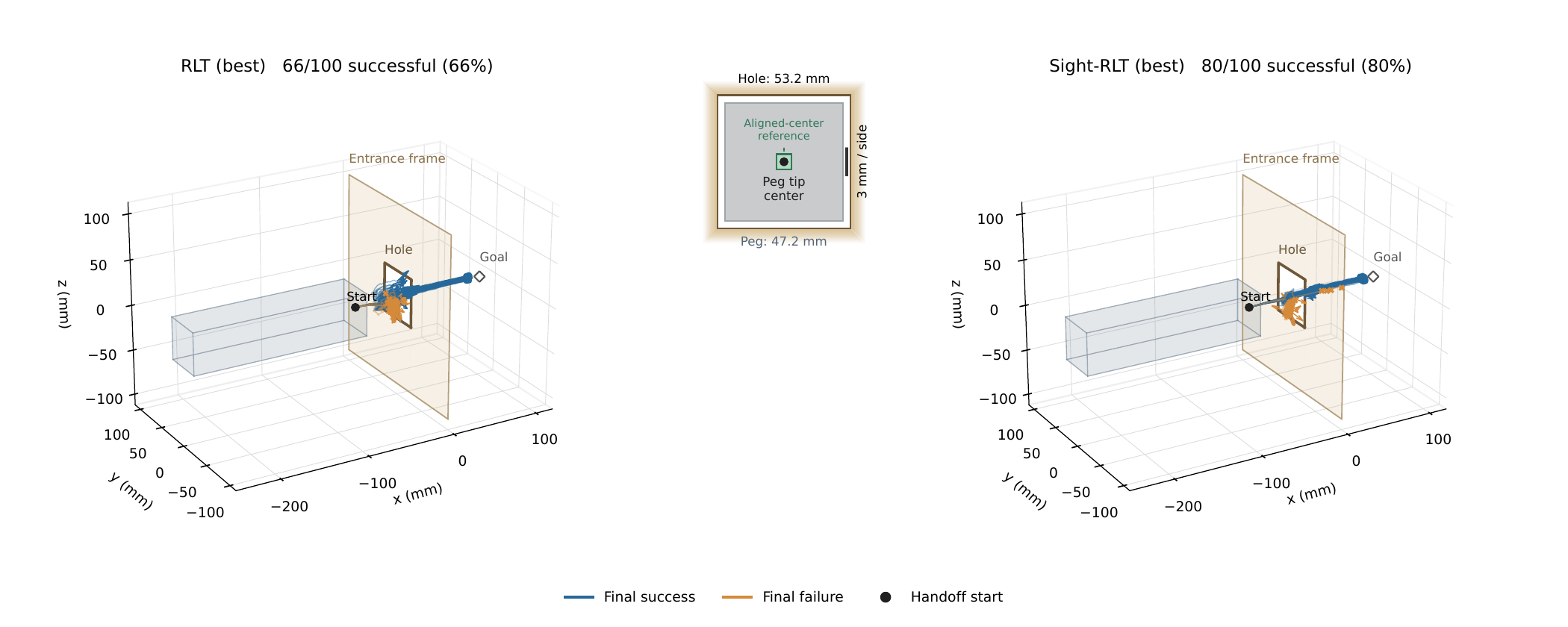
        }
        \caption{3D trajectories.}
        \label{fig:peg_fixed_3d}
    \end{subfigure}

    \medskip

    \begin{subfigure}[t]{0.49\textwidth}
        \centering
        \includegraphics[width=\linewidth]{
            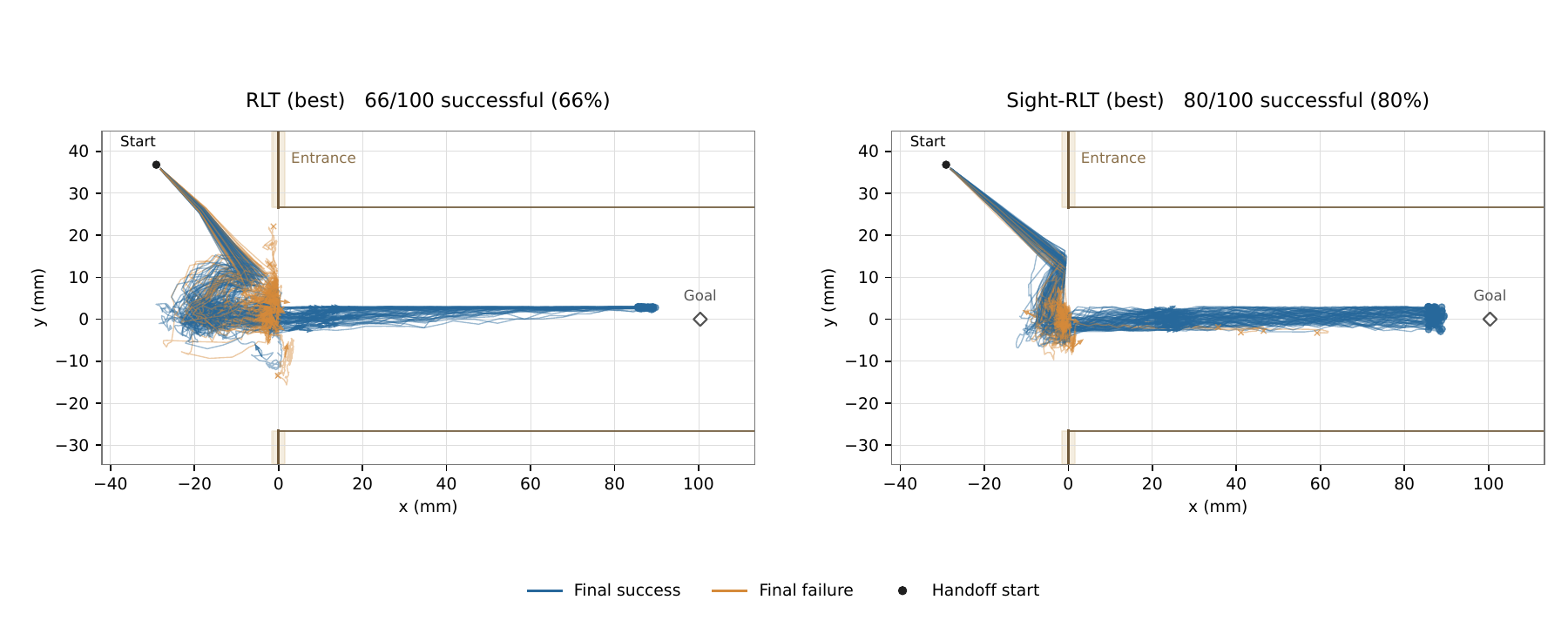
        }
        \caption{$xy$ projection.}
        \label{fig:peg_fixed_xy}
    \end{subfigure}
    \hfill
    \begin{subfigure}[t]{0.49\textwidth}
        \centering
        \includegraphics[width=\linewidth]{
            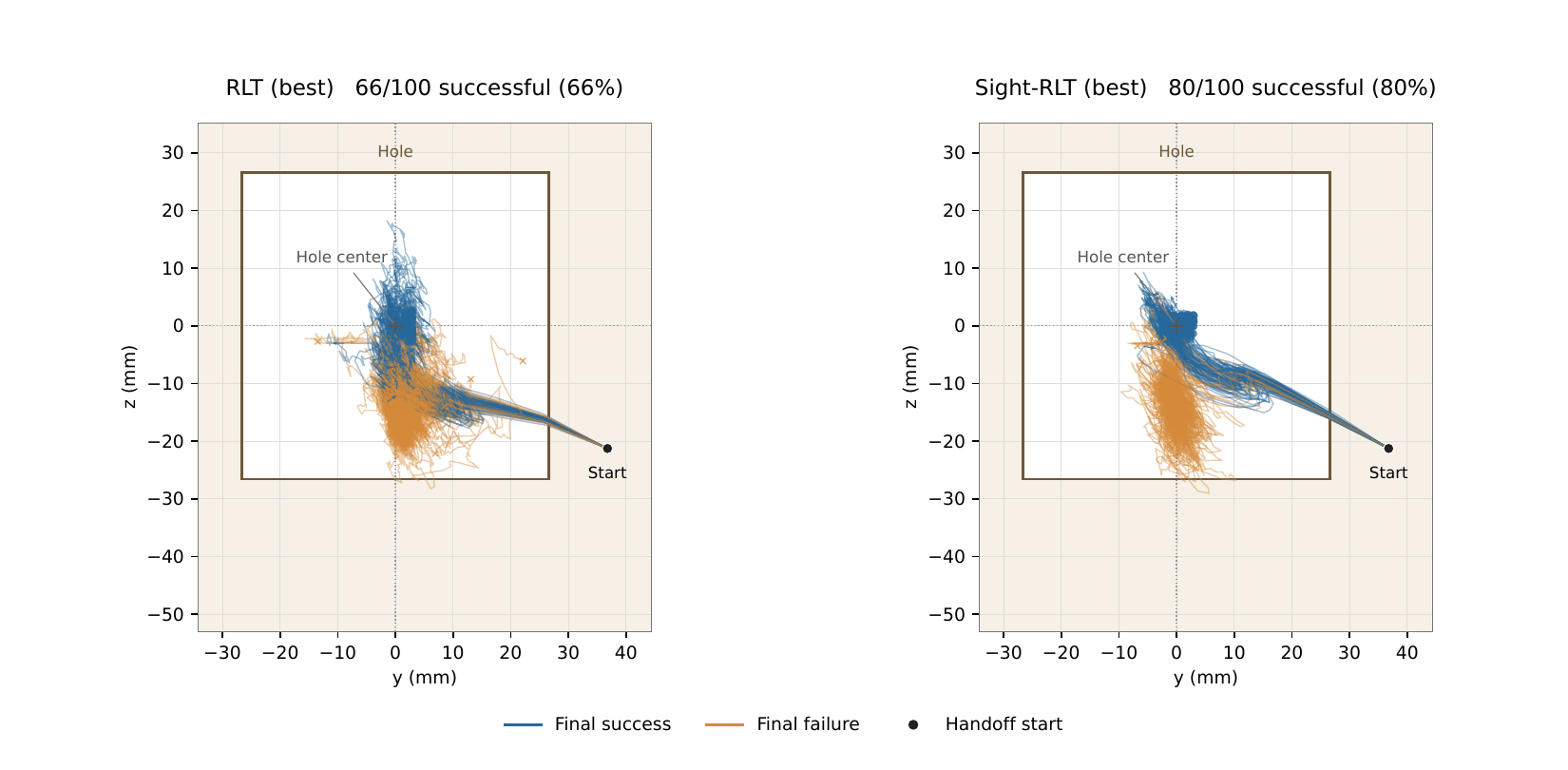
        }
        \caption{$yz$ projection.}
        \label{fig:peg_fixed_yz}
    \end{subfigure}

    \caption{
        Recovery trajectories from the same misaligned handoff
        state, with 100 rollouts for the best checkpoint of
        each method.
        Blue and orange indicate final success and failure,
        respectively, and black dots mark the handoff start.
        The projections show insertion progress and lateral
        correction from complementary views.
    }
    \label{fig:peg_fixed_recovery}
\end{figure*}

\begin{figure*}[t]
    \centering
    \includegraphics[width=\textwidth]{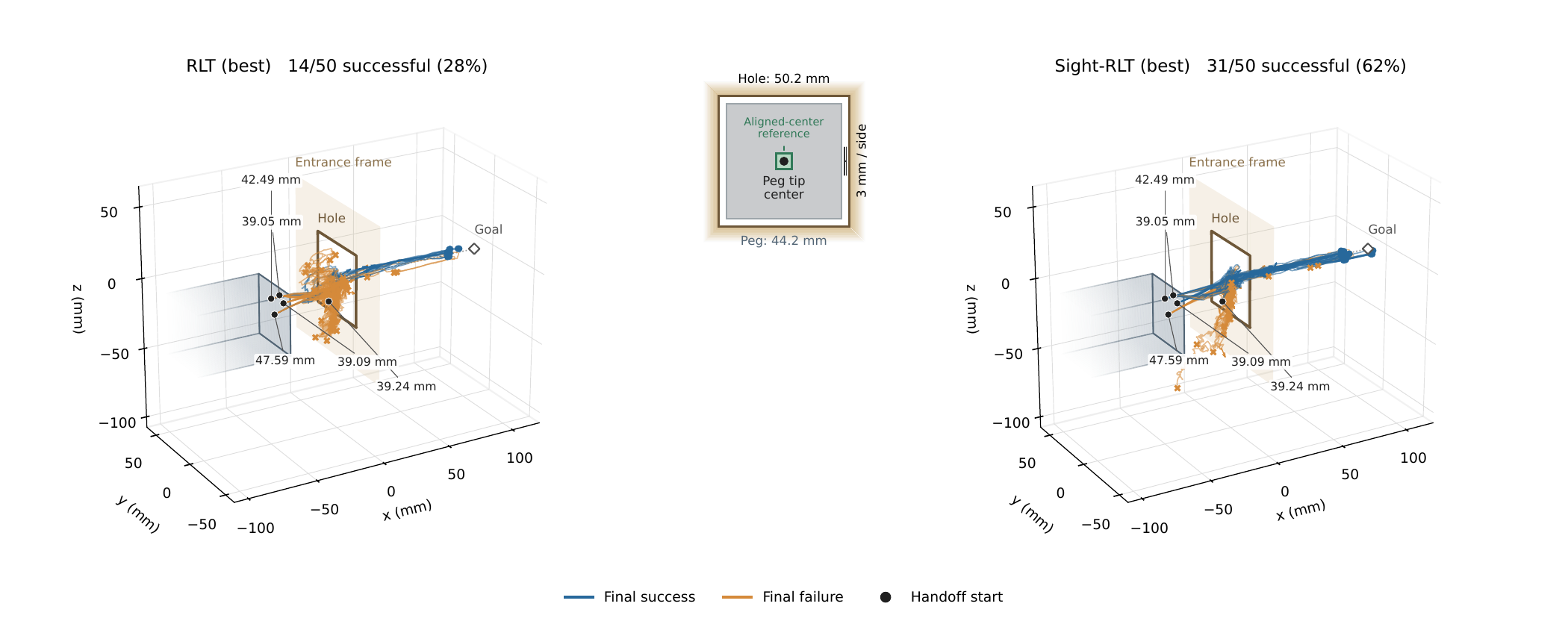}
    \caption{
        Recovery trajectories from the five handoff states
        with the largest lateral offsets.
    }
    \label{fig:peg_top5_recovery}
\end{figure*}

We examine how reliably Sight-RLT corrects lateral misalignment on PEG. Figure~\ref{fig:peg_fixed_recovery} shows repeated rollouts from a single misaligned handoff state. From this fixed state, Sight-RLT completes 80 of 100 insertions, compared with 66 for RLT. Figure~\ref{fig:peg_top5_recovery} breaks down the recovery results from the main text by showing trajectories for each of the five handoff states with the largest lateral offsets. With ten rollouts per state, Sight-RLT succeeds in 31 of 50 attempts, compared with 14 for RLT. Recovery varies across states, and neither method succeeds at the largest offset.

\begin{figure*}[t]
    \centering
    \includegraphics[width=\textwidth]{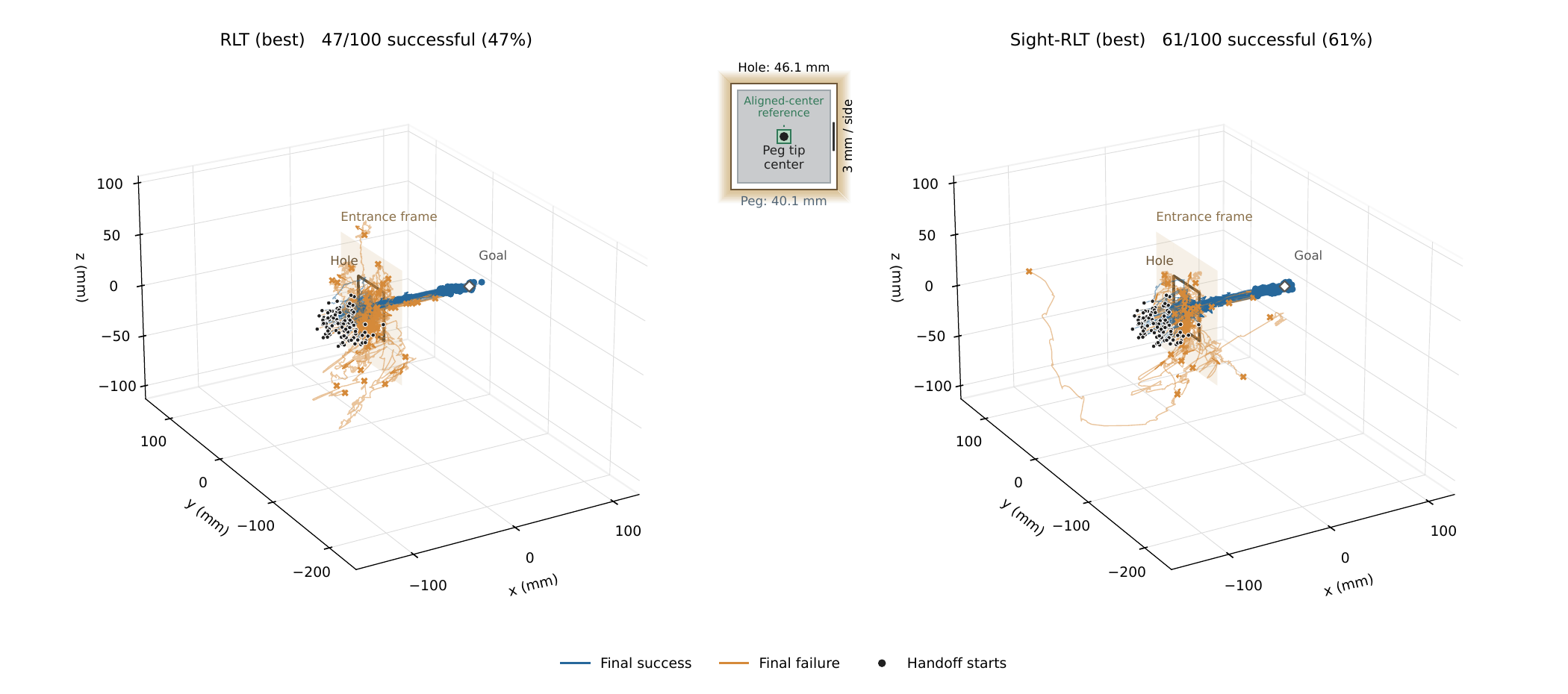}
    \caption{
        Recovery trajectories on all 100 Seen test scenes,
        with one rollout per scene for best checkpoint.
    }
    \label{fig:peg_seen100_recovery}
\end{figure*}

Figure~\ref{fig:peg_seen100_recovery} extends the comparison to all 100 seen initializations, with one rollout per initialization. Sight-RLT completes 61 insertions, compared with 47 for RLT. The higher insertion success observed in the large-offset comparison thus also holds across the full set.

\subsection{Query Scope Analysis on Three-View Tasks}
\label{sec:three_view_q_scope}

We examine alternative query scopes for standalone Action-Q on LIFT and CHARGER, both of which use three camera views. The default configuration assigns one query to each camera view and one to the full prefix. As shown in Table~\ref{tab:query_routing}, replacing the side-view query with a prompt/state ($p/s$) query lowers the mean success rate on LIFT and yields a similar mean on CHARGER. Adding a fifth query dedicated to $p/s$ improves the mean on CHARGER but lowers it on LIFT, with greater seed-to-seed variability on CHARGER. The default four-query configuration achieves the highest two-task average among the configurations examined.

The full-prefix query already attends to $p/s$ tokens, so the fifth query adds a dedicated readout rather than access to additional input information. It also increases the readout dimension from 2048 to 2560; this comparison therefore changes both query allocation and representation capacity.

\begin{table*}[t]
    \centering
    \caption{\textbf{Further analysis of query scopes on three-view tasks.} Checkmarks indicate the token scope assigned to each query. $p/s$ denotes prompt/state. Full denotes the full prefix.}
     \label{tab:query_routing}
    \begin{tabular*}{\textwidth}{@{\extracolsep{\fill}}l*{5}{c}ccc@{}}
        \toprule
        Recipe & $q_{\mathrm{base}}$ & $q_{\mathrm{wrist}}$ & $q_{\mathrm{side}}$ & $q_{\mathrm{p/s}}$ & $q_{\mathrm{full}}$ & LIFT & CHARGER & Avg \\
        \midrule
        4Q (default) & $\checkmark$ & $\checkmark$ & $\checkmark$ & & $\checkmark$ & $65.63 \pm 2.21$ & $54.30 \pm 8.04$ & $59.97$ \\
        4Q ($p/s$) & $\checkmark$ & $\checkmark$ & & $\checkmark$ & $\checkmark$ & $60.67 \pm 4.84$ & $53.70 \pm 8.74$ & $57.18$ \\
        5Q & $\checkmark$ & $\checkmark$ & $\checkmark$ & $\checkmark$ & $\checkmark$ & $60.80 \pm 3.40$ & $57.03 \pm 14.53$ & $58.92$ \\
        \bottomrule
    \end{tabular*}
\end{table*}

\subsection{Hidden-State Representation Comparison}

\begin{figure*}[t]
    \centering
    \captionsetup[subfigure]{font=small,skip=4pt}

    \begin{subfigure}[c]{0.55\textwidth}
        \centering
        \includegraphics[width=\linewidth]{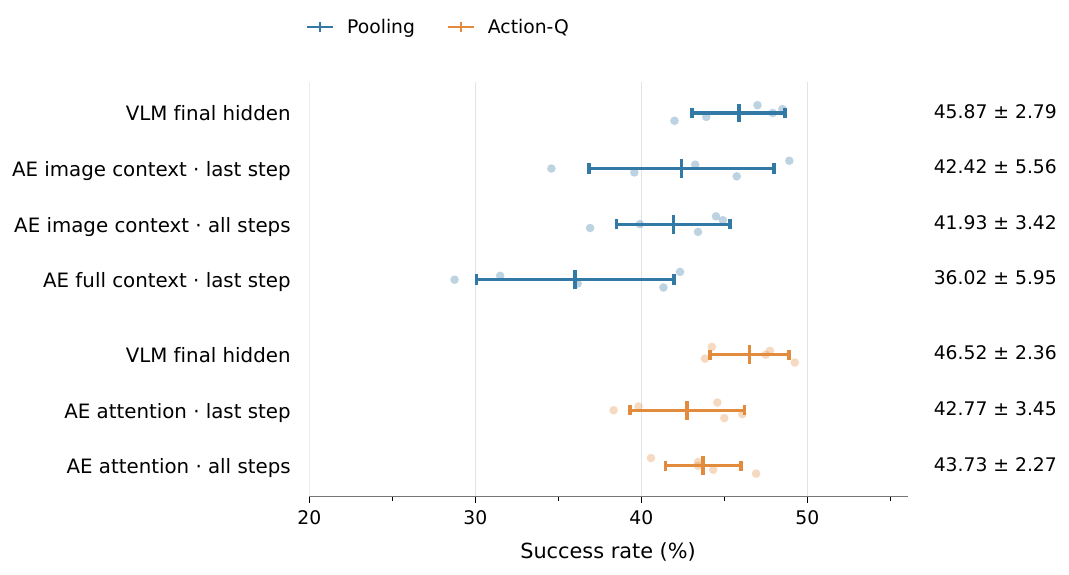}
        \caption{Representation sources with Pooling and Action-Q.}
        \label{fig:hidden_sources}
    \end{subfigure}
    \hfill
    \begin{subfigure}[c]{0.43\textwidth}
        \centering
        \includegraphics[width=\linewidth]{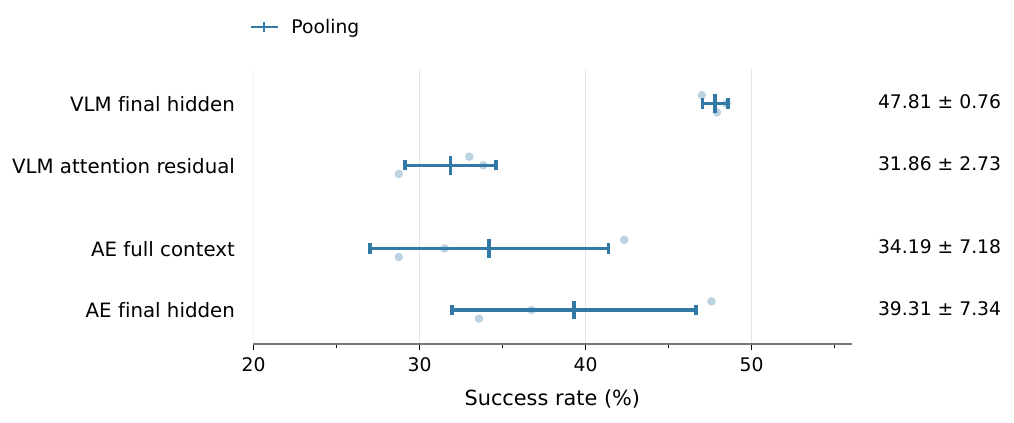}
        \caption{VLM and Action Expert extraction points with Pooling.}
        \label{fig:hidden_extraction}
    \end{subfigure}

    \caption{Comparison of representation sources for online RL. Panel (a) uses five training seeds (0–4), while panel (b) uses three matched training seeds (0–2).}
    \label{fig:hidden_selection}
\end{figure*}

To select the hidden-state input to our readout modules, we compare representation sources and extraction points on the PEG task. Figure~\ref{fig:hidden_sources} shows that VLM final hidden states achieve the highest mean success rate with both Pooling and Action-Q, reaching 45.87\% and 46.52\%. The Action Expert representations yield lower mean success rates, including features extracted at the final denoising step and aggregated across denoising steps.

Figure~\ref{fig:hidden_extraction} further compares extraction points with Pooling. VLM final hidden states achieve a mean success rate of 47.81\%, compared with 31.86\% for the VLM attention-branch output, 34.19\% for AE full context, and 39.31\% for AE final hidden states. ``VLM attention residual'' denotes the attention-branch output before residual addition. These results validate our choice of VLM final hidden states as the representation source for our readout modules.

\subsection{Real-World Execution Examples}
\label{sec:real-qualitative}

\begin{figure*}[p]
    \centering
    \captionsetup[subfigure]{font=small, skip=2pt}

    \begin{subfigure}{\textwidth}
        \centering
        \includegraphics[
            width=\linewidth,
            height=0.29\textheight,
            keepaspectratio
        ]{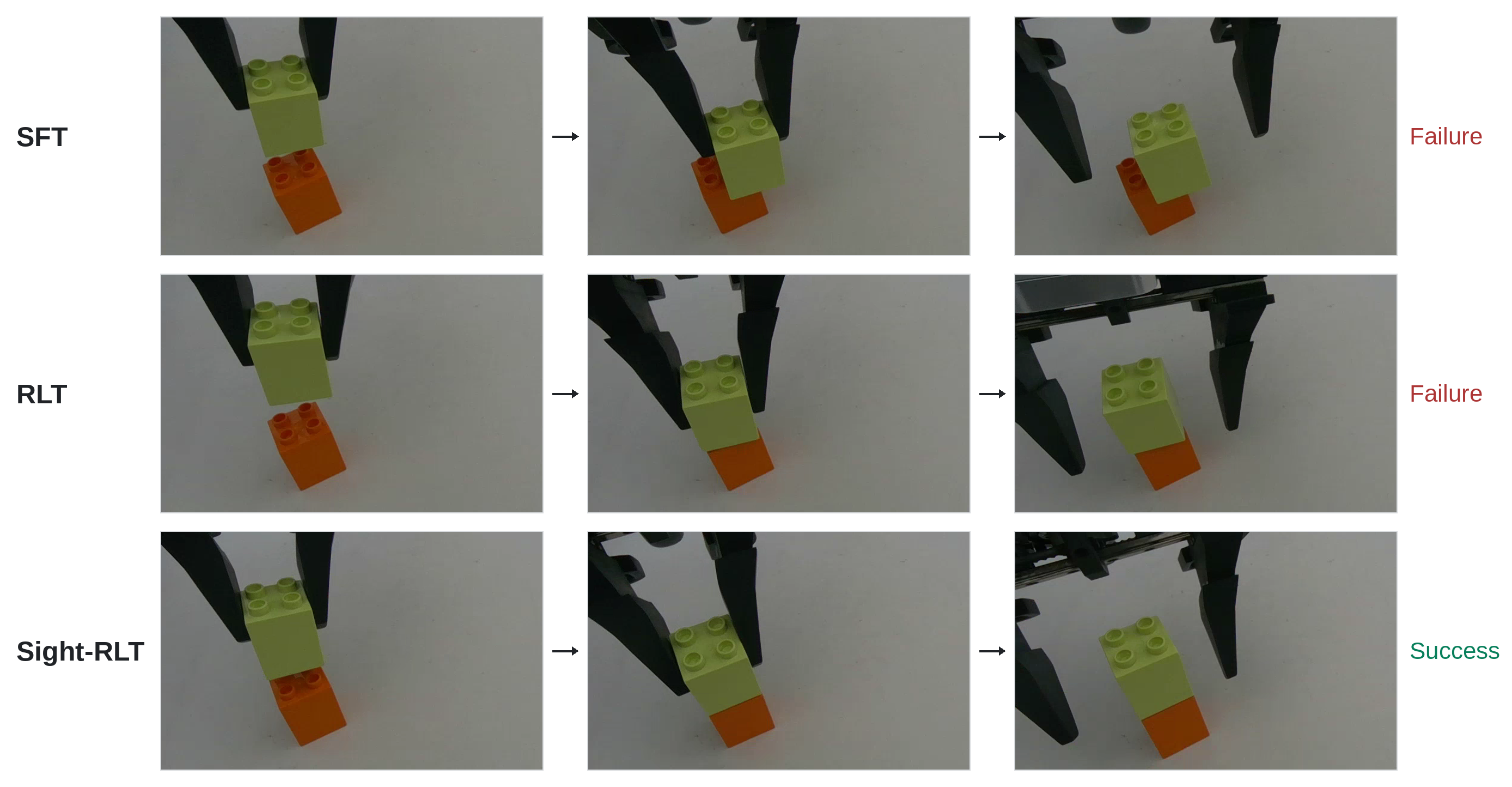}
        \caption{Block}
        \label{fig:real-block}
    \end{subfigure}

    \vspace{1pt}
    \begin{subfigure}{\textwidth}
        \centering
        \includegraphics[
            width=\linewidth,
            height=0.29\textheight,
            keepaspectratio
        ]{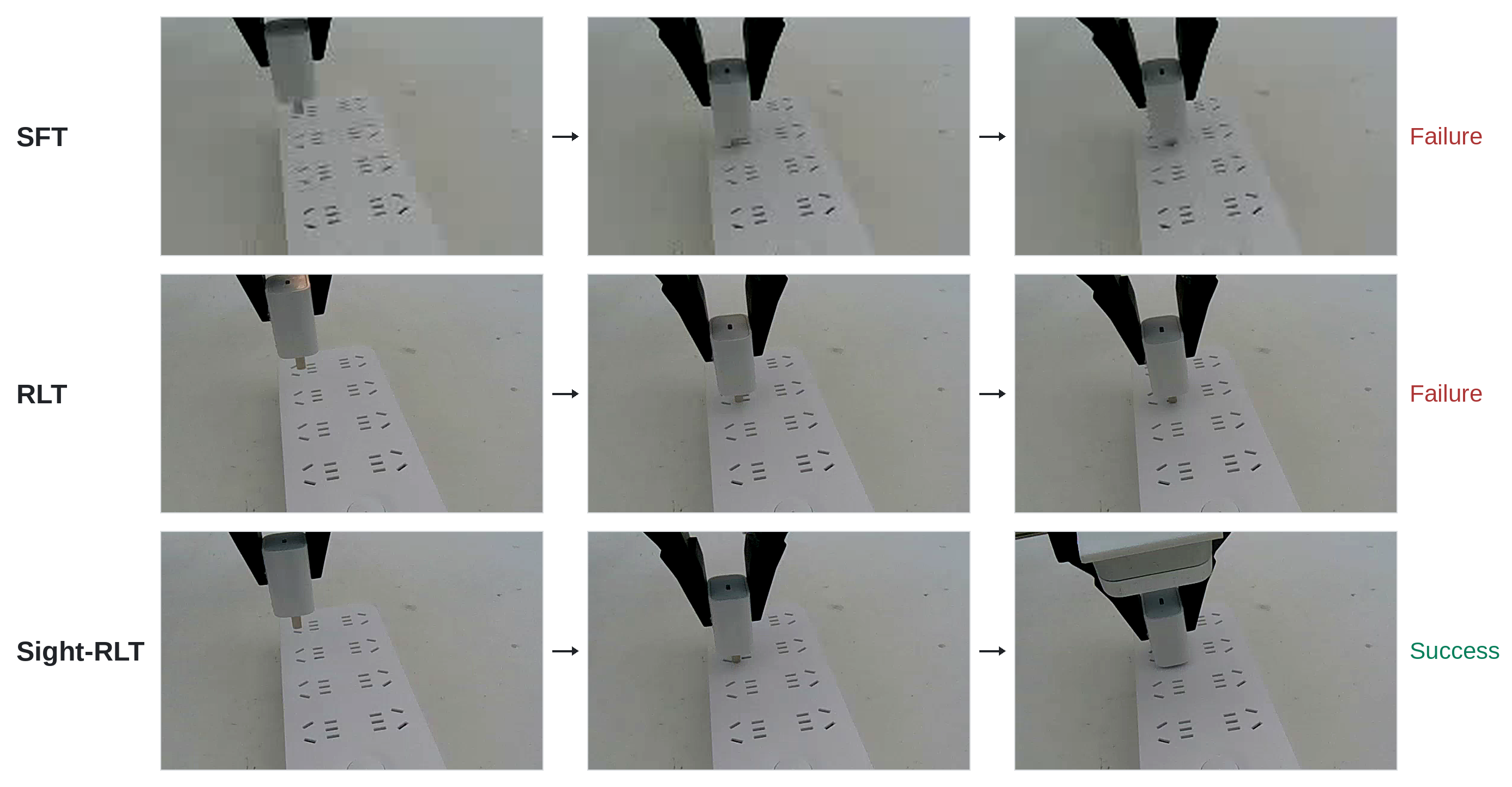}
        \caption{Charger}
        \label{fig:real-charger}
    \end{subfigure}

    \vspace{1pt}
    \begin{subfigure}{\textwidth}
        \centering
        \includegraphics[
            width=\linewidth,
            height=0.29\textheight,
            keepaspectratio
        ]{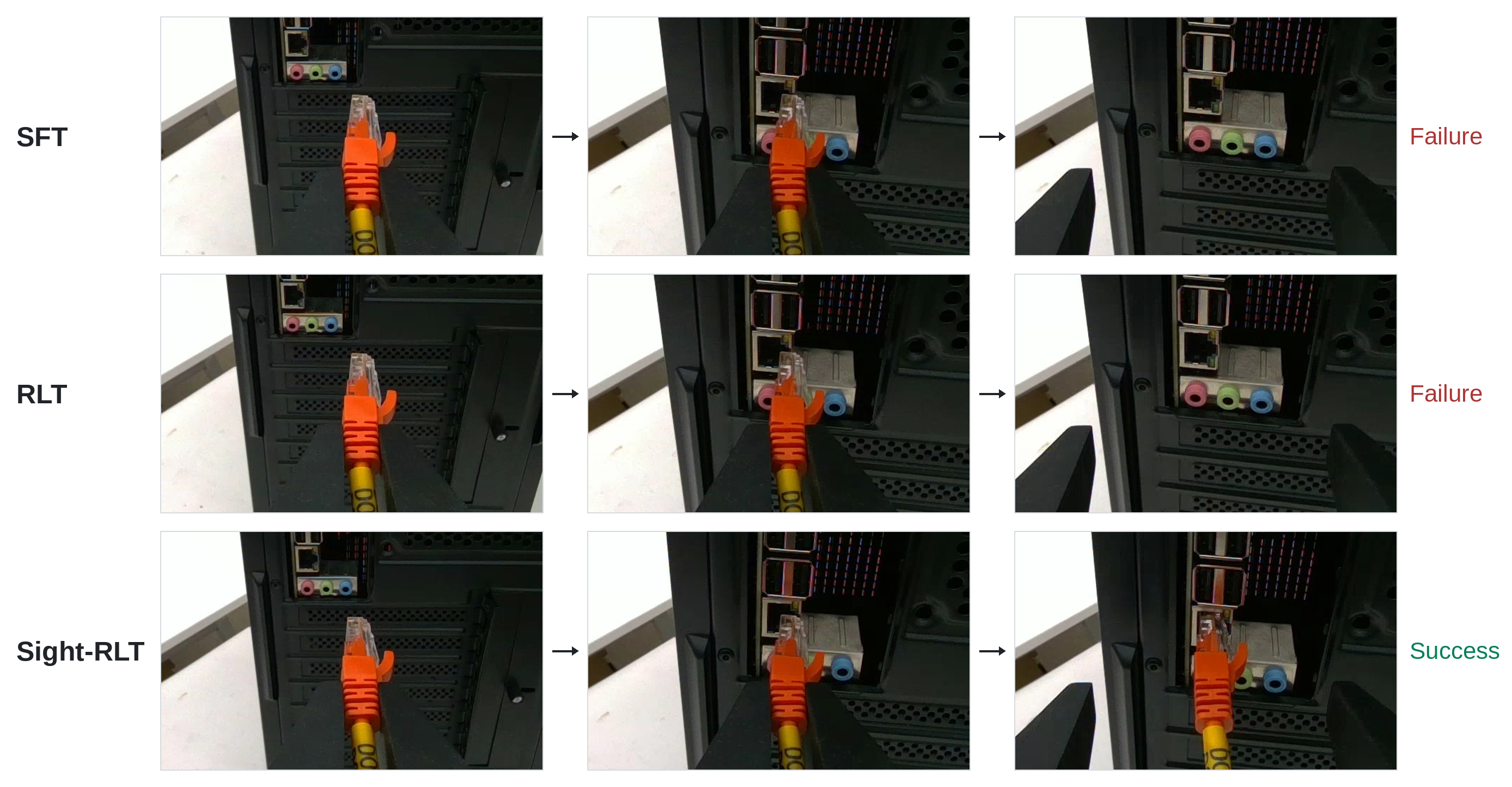}
        \caption{Cable}
        \label{fig:real-cable}
    \end{subfigure}

    \caption{Qualitative comparisons on three real-world tasks.}
    \label{fig:real-qualitative}
\end{figure*}

Figure~\ref{fig:real-qualitative} shows evaluation rollouts where Sight-RLT succeeds while SFT and RLT fail, illustrating task-specific behaviors learned by Sight-RLT. For Block, Sight-RLT aligns the upper block with the lower block and presses them together. For Charger, it aligns the plug with the socket and presses it into place, while RLT fails to align the plug and cannot insert it. For Cable, it corrects an initially offset connector and completes insertion, with the cable remaining in place after release.

\section{Real-world Setup}
\label{app:realworld_setup}

We conduct real-world experiments on a dual-ARX5 platform equipped with three Intel RealSense D405 cameras. The policies receive RGB images and proprioceptive observations. Figure~\ref{fig:real_setup} shows the experimental setup.

We follow the overall real-world training procedure of RLT. After task-specific supervised fine-tuning, we freeze the VLA and representation modules and train lightweight TD3 with behavior-cloning regularization. For Block, the base VLA handles the initial task stages, and a human operator switches control to the RL policy for the critical phase. Human interventions are allowed during training, and each episode receives a sparse reward. We initialize each method with 10,000 gradient updates on 20 shared VLA warmup episodes, followed by 30 online episodes per method, with updates performed after each episode.

Inspired by emphasizing recent experience~\cite{wang2019boosting}, we sample episode $i$ during online RL with probability
\[
P(i) = \frac{2^{-(N-i)/h}}{\sum_{j=1}^{N}2^{-(N-j)/h}},
\]
where the $N$ episodes in replay are ordered from oldest to newest. We then uniformly sample a transition within the selected episode. We set $h=10$. This rule applies to both warmup and online data. Same as RLT, replay windows use a stride of 2 to improve data utilization. We perform 5 critic updates per newly added transition and 1 actor update for every 2 critic updates.

\paragraph{Block.}
The robot grasps a green block and inserts it into an orange block. RL focuses on the final alignment and insertion phase. A trial succeeds if the orange block remains attached when an operator lifts the green block after gripper release.

\paragraph{Charger.}
The robot inserts a charger into a socket. Each trial starts with the charger held in the gripper. RL focuses on alignment and insertion. Success is judged by complete insertion after gripper release.

\paragraph{Cable.}
The robot inserts an Ethernet cable connector into a port. Each trial starts with the connector held in the gripper. RL focuses on alignment and insertion. Success is judged by complete insertion after gripper release.

\section{Simulation Setup}
\label{app:sim_setup}

\subsection{ManiSkill-Fine}
\label{app:maniskill_fine}

\begin{figure*}[t]
    \centering
    \setlength{\tabcolsep}{3pt}

    \begin{tabular}{
        @{}
        >{\centering\arraybackslash}m{0.03\textwidth}
        *{4}{>{\centering\arraybackslash}m{0.225\textwidth}}
        @{}
    }
        \rotatebox{90}{\footnotesize Initial state}
        & \includegraphics[width=\linewidth]{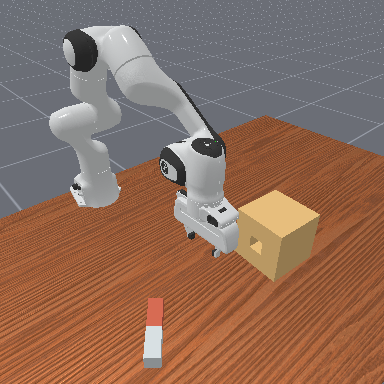}
        & \includegraphics[width=\linewidth]{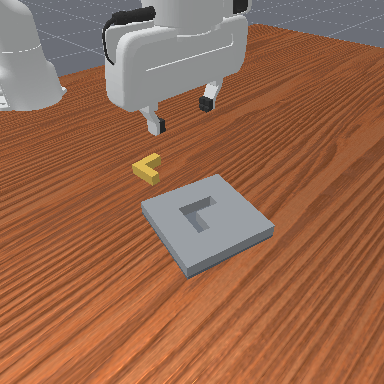}
        & \includegraphics[width=\linewidth]{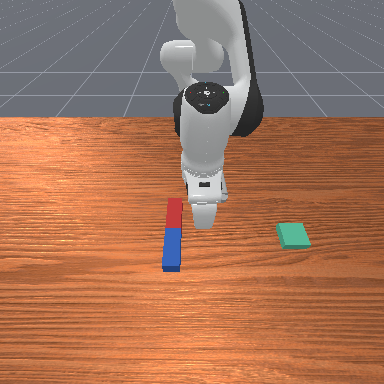}
        & \includegraphics[width=\linewidth]{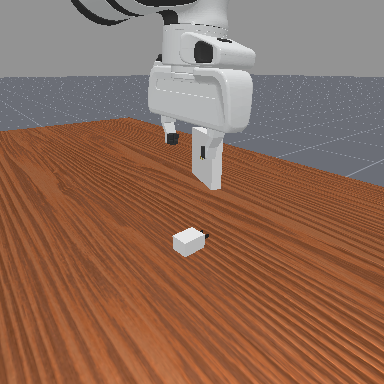}
        \\[3pt]

        & \tikz{
            \draw[
                -{Stealth[length=1.8mm,width=2mm]},
                line width=0.8pt,
                draw=black!70
            ] (0,0) -- (0,-0.45);
        }
        & \tikz{
            \draw[
                -{Stealth[length=1.8mm,width=2mm]},
                line width=0.8pt,
                draw=black!70
            ] (0,0) -- (0,-0.45);
        }
        & \tikz{
            \draw[
                -{Stealth[length=1.8mm,width=2mm]},
                line width=0.8pt,
                draw=black!70
            ] (0,0) -- (0,-0.45);
        }
        & \tikz{
            \draw[
                -{Stealth[length=1.8mm,width=2mm]},
                line width=0.8pt,
                draw=black!70
            ] (0,0) -- (0,-0.45);
        }
        \\[3pt]

        \rotatebox{90}{\footnotesize Final state}
        & \includegraphics[width=\linewidth]{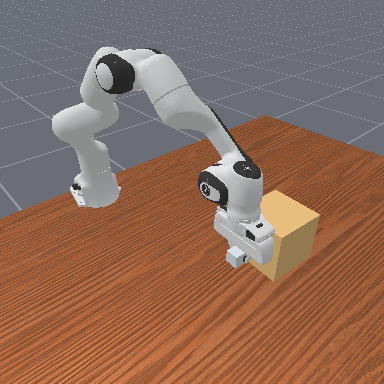}
        & \includegraphics[width=\linewidth]{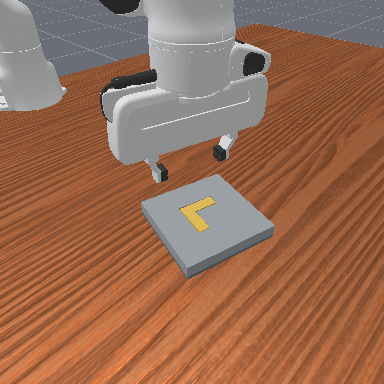}
        & \includegraphics[width=\linewidth]{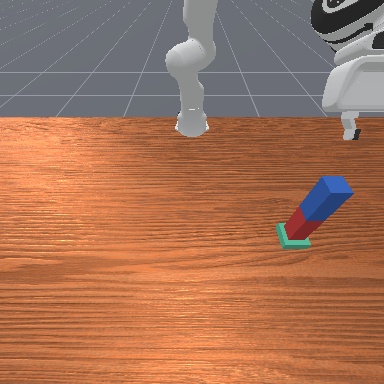}
        & \includegraphics[width=\linewidth]{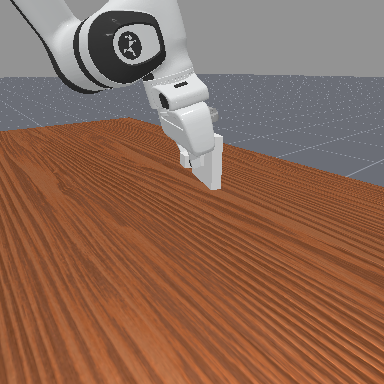}
        \\

        & \subcaptionbox{PEG\label{fig:fine-peg}}[\linewidth]{}
        & \subcaptionbox{KIT\label{fig:fine-kit}}[\linewidth]{}
        & \subcaptionbox{LIFT\label{fig:fine-lift}}[\linewidth]{}
        & \subcaptionbox{CHARGER\label{fig:fine-charger}}[\linewidth]{}
    \end{tabular}

    \caption{Initial and completed states in ManiSkill-Fine.}
    \label{fig:fine-task-examples}
\end{figure*}

ManiSkill-Fine comprises four precision-manipulation tasks: PEG, KIT, LIFT, and CHARGER. They cover horizontal insertion, shape-constrained placement, stable upright placement, and two-pin insertion. Figure~\ref{fig:fine-task-examples} illustrates the initial and completed states of each task.

\paragraph{PEG.}
The robot picks up a square peg and inserts it horizontally into a matching square hole, requiring precise alignment between the peg and the hole.

\paragraph{KIT.}
The robot picks up an L-shaped piece and fits it into a matching slot, requiring coordinated position and orientation alignment.

\paragraph{LIFT.}
The robot picks up a horizontal rod and places it upright on a small pedestal. The task requires stable placement after the gripper releases the object.

\paragraph{CHARGER.}
The robot picks up a charger and inserts both pins into a wall socket, requiring precise alignment with the receptacle.

\paragraph{Experimental protocol.}
All tasks use visual observations and robot proprioception with sparse success rewards. Within each task, readout comparisons share the same demonstrations, frozen base-policy checkpoint, environment, and online interaction budget. We evaluate both seen and unseen initializations. Unseen configurations are excluded from demonstration collection, online training, and model selection. For ManiSkill-Fine, each training run contains 500 episodes, including 100 warmup episodes. For each training seed, we average success rates over three flow sampling seeds (0, 1, 2) and four late-training checkpoints (episodes 440, 460, 480, and 500). Each checkpoint is evaluated over 100 episodes per initialization split and flow sampling seed. We then report the mean and standard deviation across five training seeds (0--4). The reset seeds are 7--106 for seen initializations and 1007--1106 for unseen initializations.

The ManiSkill-Fine task implementations, demonstration datasets, and training and evaluation configurations are available in our \href{https://github.com/theSleepyPig/Sight-RLT}{public repository}.

\section{Implementation Details}
\label{app:training_details}

\subsection{Probe Details}
\label{app:probe}

We evaluate frozen RLT, Pooling, Action-Q, and Sight-RLT representations on base-policy rollouts. Each task uses 100 environment seeds with three rollouts per environment. Probes use frozen representations extracted from critical-phase observations. Environments are split into 80 training, 10 validation, and 10 test environments. Probes are fitted separately for each task.

Probes predict object position and a 6D rotation representation relative to the task target frame. Peg additionally predicts half-length and cross-section half-width. Input features are standardized using training-split statistics, and targets use fixed task-specific scales. The loss averages coordinate MSE within each target group, then averages equally across position, rotation, and for Peg size.

We use Ridge and MLP probes. For Ridge, Sight-RLT concatenates Pooling and Action-Q features, and regularization strength is selected using validation loss. Single-representation MLPs have two hidden layers of width 256 same as our online RL pipeline. The Sight-RLT MLP follows the late-fusion design, with one independent 256-unit hidden layer for each input branch, followed by concatenation and a shared 256-unit hidden layer. All hidden layers use SiLU. Probe weights are trained from scratch while representations remain frozen.

MLPs are trained for 20,000 steps with AdamW, batch size 256, peak learning rate $10^{-3}$, weight decay $10^{-6}$, and gradient-norm clipping at 1. Training frames are sampled uniformly with replacement. The learning-rate schedule uses a 100-step warmup and cosine decay to 0.1 times the peak rate. Validation runs every 100 steps, and the checkpoint with the lowest environment-averaged validation loss is selected. MLP results are averaged over three training seeds.

Position errors are reported in millimeters, including 3D distance and task-specific position components. Rotation error is the angular difference between predicted and ground-truth orientations, reported in degrees. Errors are averaged over frames within each trajectory, then over trajectories within each environment, and finally over environments. Table~\ref{tab:probe-details} reports absolute errors.

\begin{table*}[t]
\centering
\small
\caption{ManiSkill-Fine success rates (\%) under seen and unseen initializations. For online RL methods, we report the mean $\pm$ standard deviation across five training seeds, with Overall denoting the four-task average.}
\label{tab:custom-tasks-main-std}
\begin{tabular}{@{}lccccc@{}}
\toprule
& \multicolumn{5}{c}{\textbf{Seen}} \\
\cmidrule(lr){2-6}
Method & PEG & KIT & LIFT & CHARGER & Overall \\
\midrule
$\pi_{0.5}$~\cite{intelligence2025pi05} & $29.00$ & $\underline{40.00}$ & $64.67$ & $31.67$ & $41.33$ \\
PD~\cite{yuan2025policy} & $34.52 \pm 0.93$ & $39.42 \pm 2.50$ & $64.83 \pm 3.65$ & $33.17 \pm 1.60$ & $42.98 \pm 1.13$ \\
PLD~\cite{xiao2026selfpld} & $\underline{35.60} \pm 3.08$ & $39.83 \pm 3.17$ & $\mathbf{70.35} \pm 3.54$ & $37.15 \pm 1.83$ & $45.73 \pm 1.26$ \\
RLT~\cite{xu2026rl} & $33.62 \pm 3.30$ & $37.72 \pm 6.97$ & $63.30 \pm 1.12$ & $\underline{67.63} \pm 8.45$ & $\underline{50.57} \pm 3.94$ \\
Sight-RLT (Ours) & $\mathbf{50.90} \pm 4.20$ & $\mathbf{53.95} \pm 3.34$ & $\underline{68.20} \pm 5.24$ & $\mathbf{74.30} \pm 2.68$ & $\mathbf{61.84} \pm 2.59$ \\
\midrule
& \multicolumn{5}{c}{\textbf{Unseen}} \\
\cmidrule(lr){2-6}
Method & PEG & KIT & LIFT & CHARGER & Overall \\
\midrule
$\pi_{0.5}$~\cite{intelligence2025pi05} & $6.00$ & $\underline{29.33}$ & $32.67$ & $21.33$ & $22.33$ \\
PD~\cite{yuan2025policy} & $7.55 \pm 0.35$ & $28.60 \pm 1.32$ & $38.08 \pm 0.81$ & $20.70 \pm 1.16$ & $23.73 \pm 0.71$ \\
PLD~\cite{xiao2026selfpld} & $7.72 \pm 0.97$ & $29.28 \pm 2.55$ & $\underline{41.58} \pm 2.04$ & $22.82 \pm 1.50$ & $25.35 \pm 0.62$ \\
RLT~\cite{xu2026rl} & $\underline{8.87} \pm 0.78$ & $28.40 \pm 5.30$ & $40.43 \pm 2.06$ & $\underline{50.20} \pm 6.96$ & $\underline{31.98} \pm 2.62$ \\
Sight-RLT (Ours) & $\mathbf{13.43} \pm 1.38$ & $\mathbf{40.22} \pm 2.60$ & $\mathbf{52.40} \pm 3.24$ & $\mathbf{56.02} \pm 1.56$ & $\mathbf{40.52} \pm 1.43$ \\
\bottomrule
\end{tabular}
\end{table*}

\begin{table*}[t]
\centering
\small
\setlength{\tabcolsep}{4pt}
\renewcommand{\arraystretch}{1.08}
\caption{Detailed task-relevant geometry decoding errors on ManiSkill-Fine. Lower is better. Bold means have lower error than RLT.}
\label{tab:probe-details}
\resizebox{\textwidth}{!}{%
\begin{tabular}{@{}lrrrrrrrr@{}}
\toprule
& \multicolumn{4}{c}{Ridge} & \multicolumn{4}{c}{MLP} \\
\cmidrule(lr){2-5}\cmidrule(lr){6-9}
Metric $\downarrow$
& \multicolumn{1}{c}{RLT}
& \multicolumn{1}{c}{Pooling}
& \multicolumn{1}{c}{Action-Q}
& \multicolumn{1}{c}{Sight-RLT}
& \multicolumn{1}{c}{RLT}
& \multicolumn{1}{c}{Pooling}
& \multicolumn{1}{c}{Action-Q}
& \multicolumn{1}{c}{Sight-RLT} \\
\midrule
\multicolumn{9}{l}{\textit{PEG}} \\
Lateral position $YZ$ (mm)
& $14.30$ & $\mathbf{11.32}$ & $\mathbf{12.95}$ & $\mathbf{10.90}$
& $11.21 \pm 0.40$ & $\mathbf{10.09 \pm 0.28}$ & $11.31 \pm 0.49$ & $\mathbf{10.27 \pm 0.37}$ \\
Axial position $X$ (mm)
& $8.42$ & $\mathbf{6.57}$ & $8.78$ & $\mathbf{6.31}$
& $8.57 \pm 0.04$ & $\mathbf{7.01 \pm 0.09}$ & $\mathbf{8.35 \pm 0.08}$ & $\mathbf{7.65 \pm 0.26}$ \\
3D position (mm)
& $18.27$ & $\mathbf{14.30}$ & $\mathbf{17.06}$ & $\mathbf{13.70}$
& $15.98 \pm 0.22$ & $\mathbf{13.65 \pm 0.27}$ & $\mathbf{15.44 \pm 0.50}$ & $\mathbf{14.15 \pm 0.35}$ \\
Relative rotation ($^\circ$)
& $5.00$ & $\mathbf{3.90}$ & $\mathbf{4.16}$ & $\mathbf{3.47}$
& $4.47 \pm 0.07$ & $\mathbf{4.11 \pm 0.14}$ & $\mathbf{4.41 \pm 0.17}$ & $\mathbf{4.06 \pm 0.46}$ \\
\midrule
\multicolumn{9}{l}{\textit{LIFT}} \\
Horizontal position $XY$ (mm)
& $10.07$ & $\mathbf{6.15}$ & $\mathbf{7.21}$ & $\mathbf{5.90}$
& $7.61 \pm 0.15$ & $\mathbf{5.08 \pm 0.17}$ & $\mathbf{5.84 \pm 0.05}$ & $\mathbf{4.86 \pm 0.11}$ \\
Height $Z$ (mm)
& $5.40$ & $\mathbf{4.45}$ & $\mathbf{4.76}$ & $\mathbf{4.16}$
& $3.92 \pm 0.17$ & $\mathbf{3.22 \pm 0.39}$ & $\mathbf{3.33 \pm 0.10}$ & $\mathbf{3.18 \pm 0.15}$ \\
3D position (mm)
& $12.23$ & $\mathbf{8.11}$ & $\mathbf{9.28}$ & $\mathbf{7.69}$
& $9.24 \pm 0.22$ & $\mathbf{6.46 \pm 0.37}$ & $\mathbf{7.25 \pm 0.06}$ & $\mathbf{6.26 \pm 0.15}$ \\
Relative rotation ($^\circ$)
& $15.59$ & $\mathbf{4.27}$ & $\mathbf{7.70}$ & $\mathbf{3.99}$
& $8.51 \pm 1.46$ & $\mathbf{3.05 \pm 0.70}$ & $\mathbf{7.21 \pm 1.09}$ & $\mathbf{3.44 \pm 1.01}$ \\
\midrule
\multicolumn{9}{l}{\textit{KIT}} \\
Horizontal position $XY$ (mm)
& $3.23$ & $\mathbf{2.27}$ & $\mathbf{2.49}$ & $\mathbf{2.14}$
& $2.17 \pm 0.04$ & $\mathbf{1.63 \pm 0.01}$ & $\mathbf{1.83 \pm 0.03}$ & $\mathbf{1.60 \pm 0.04}$ \\
Height $Z$ (mm)
& $2.18$ & $\mathbf{1.57}$ & $\mathbf{1.69}$ & $\mathbf{1.50}$
& $2.05 \pm 0.03$ & $\mathbf{1.54 \pm 0.10}$ & $\mathbf{1.68 \pm 0.15}$ & $\mathbf{1.46 \pm 0.04}$ \\
3D position (mm)
& $4.21$ & $\mathbf{2.99}$ & $\mathbf{3.26}$ & $\mathbf{2.83}$
& $3.24 \pm 0.04$ & $\mathbf{2.47 \pm 0.08}$ & $\mathbf{2.71 \pm 0.09}$ & $\mathbf{2.39 \pm 0.06}$ \\
Relative rotation ($^\circ$)
& $4.70$ & $\mathbf{3.84}$ & $\mathbf{4.20}$ & $\mathbf{3.63}$
& $3.22 \pm 0.14$ & $\mathbf{2.22 \pm 0.05}$ & $\mathbf{2.49 \pm 0.04}$ & $\mathbf{2.17 \pm 0.08}$ \\
\midrule
\multicolumn{9}{l}{\textit{CHARGER}} \\
Lateral position $YZ$ (mm)
& $3.57$ & $\mathbf{3.28}$ & $\mathbf{3.02}$ & $\mathbf{2.79}$
& $2.35 \pm 0.04$ & $\mathbf{2.25 \pm 0.02}$ & $\mathbf{2.21 \pm 0.01}$ & $\mathbf{2.10 \pm 0.02}$ \\
Axial position $X$ (mm)
& $0.79$ & $\mathbf{0.76}$ & $0.93$ & $\mathbf{0.73}$
& $0.78 \pm 0.05$ & $0.82 \pm 0.10$ & $0.87 \pm 0.09$ & $\mathbf{0.72 \pm 0.09}$ \\
3D position (mm)
& $3.76$ & $\mathbf{3.44}$ & $\mathbf{3.29}$ & $\mathbf{2.98}$
& $2.62 \pm 0.06$ & $\mathbf{2.54 \pm 0.04}$ & $\mathbf{2.53 \pm 0.06}$ & $\mathbf{2.36 \pm 0.05}$ \\
Relative rotation ($^\circ$)
& $2.16$ & $\mathbf{1.89}$ & $\mathbf{2.02}$ & $\mathbf{1.83}$
& $1.98 \pm 0.06$ & $\mathbf{1.83 \pm 0.01}$ & $2.01 \pm 0.01$ & $\mathbf{1.80 \pm 0.02}$ \\
\bottomrule
\end{tabular}%
}
\end{table*}

\end{document}